\PassOptionsToPackage{table}{xcolor}
\documentclass{ifm-tr}

\usepackage{amsmath,amsfonts,bm}

\def\eqref#1{equation~\ref{#1}}

\def\1{\bm{1}}

\def\rh{{\textnormal{h}}}

\DeclareMathAlphabet{\mathsfit}{\encodingdefault}{\sfdefault}{m}{sl}
\SetMathAlphabet{\mathsfit}{bold}{\encodingdefault}{\sfdefault}{bx}{n}

\newcommand{\E}{\mathbb{E}}

\newcommand{\R}{\mathbb{R}}

\IfFileExists{type1ec.sty}{}{\usepackage{lmodern}}

\usepackage{amsmath,amsfonts,amssymb,mathtools,bm}
\usepackage{amsthm}
\usepackage{thmtools}
\IfFileExists{algorithm.sty}{\usepackage{algorithm}}{}
\IfFileExists{algpseudocode.sty}{\usepackage{algpseudocode}}{}
\usepackage{enumitem}
\IfFileExists{siunitx.sty}{\usepackage{siunitx}}{}
\usepackage{float}
\usepackage{placeins}

\usepackage{capt-of}   % [H] keeps appendix tables next to their text
\usepackage{tikz}
\usetikzlibrary{arrows.meta,fit,backgrounds,positioning,patterns,decorations.pathmorphing,calc,shapes.geometric}
\usepackage[utf8]{inputenc}
\usepackage{url}
\usepackage{xurl}
\usepackage{booktabs}
\usepackage{nicefrac}
\usepackage{graphicx}
\usepackage{tabularx}
\usepackage{xspace}
\usepackage{multirow}
\usepackage{makecell}
\usepackage{wrapfig}
\usepackage{lipsum}
\ifdefined\XeTeXrevision
  \providecommand{\faLightbulb}{}
\else
  \IfFileExists{fontawesome5.sty}{\usepackage{fontawesome5}}{\providecommand{\faLightbulb}{}}
\fi
\usepackage{xcolor}
\usepackage{listings}
\newcommand\rurl[1]{\href{https://#1}{\nolinkurl{#1}}}
\newcommand\grurl[1]{\href{https://github.com/#1}{\nolinkurl{#1}}}
\newcommand\hrurl[1]{\href{https://huggingface.co/#1}{\nolinkurl{#1}}}
\newcommand\wrurl[1]{\href{https://wandb.ai/#1}{\nolinkurl{#1}}}

\definecolor{memblue}{HTML}{1F4E9A}
\newcommand{\model}{MemCWM\xspace}

\definecolor{colbg}{HTML}{F2F2F2}
\definecolor{dimrule}{HTML}{CCCCCC}
\definecolor{cellHighlight}{HTML}{dbefff}
\newcommand{\HL}{\cellcolor{cellHighlight}}

\definecolor{blue-primary}{HTML}{0081FB}
\definecolor{blue-light}{HTML}{D4ECFF}
\definecolor{boxgreen}{HTML}{009900}
\definecolor{boxred}{HTML}{FF0000}
\usepackage[outline]{contour}
\contourlength{0.25pt}
\DeclareRobustCommand{\whiteshadow}[1]{{\contourlength{0.5pt}\contour{black!90}{\textls[90]{\textcolor{white}{#1}}}}}
\newtcolorbox{keytakeaways}[2][]{
    enhanced,
    colback=blue-light,
    colframe=blue-primary,
    colbacktitle=blue-primary,
    coltitle=white,
    fonttitle=\bfseries\large\color{white},
    title={\faLightbulb\, #2},
    after=\par\vspace{0.5em},
    arc=2.5pt,
    boxrule=0.6pt,
    left=9pt, right=9pt, top=8pt, bottom=8pt,
    drop fuzzy shadow,
    #1
}

\newcommand{\dataset}{CARLA-Revisit\xspace}
\newcommand{\scwm}{Streaming CWM\xspace}

\title{\rmfamily\bfseries \texorpdfstring{\textit{\textcolor{memblue}{Mem}CWM}}{MemCWM}: Memory for Revisits in Code World Models}

\author{Duy Le Dinh Anh, Tingting Liao, Dequan Yang, Xuezhi Liang, Guangyi Liu}
\affiliation{Mohamed bin Zayed University of Artificial Intelligence}
\metadata[Project page]{\url{https://leduy99.github.io/MemCWM}}
\metadata[Code]{\url{https://github.com/leduy99/MemCWM}}

\abstract{A code world model keeps its world as code and renders it with a video model through a proxy of depth and semantic
classes. Structure persists in the code, but appearance exists only in the frames the renderer generated, and the
renderer sees only a few seconds of them: when the camera returns to a facade, the proxy says where it is, but not what
it looked like. A code world model needs no estimated geometry to remember: the proxy gives depth for every pixel, and
the camera is part of the state. \model lifts each pixel of the frame being rendered with its proxy depth, projects it
into keyframes the renderer generated, and keeps the colour where a keyframe saw the same surface. The result is written
into the reference channel the renderer already reads: no added attention tokens, no trainable module, no per-scene optimization. A
revisit gate shows memory only on surfaces that have left the recent past or are now seen from much farther. We build it into a causal, four-step renderer
on LTX-2.3 and render \dataset with ground truth for both visits. There, memory lowers the renderer's LPIPS to its own first visits from .542 to .474
at 8\% extra cost and keeps it closer to ground truth than every runnable baseline. Reading memory through the coarse
proxy does nearly as well as through exact depth, and memory does better than doubling the renderer's history at about a seventh
of the extra time. Back at the start of a walk round a block, memory restores the close view the renderer drew two minutes earlier, which
its recent, distant views of the place could not keep.
}

\begin{document}
\maketitle

\begin{figure}[H]
\centering
\includegraphics[width=\linewidth]{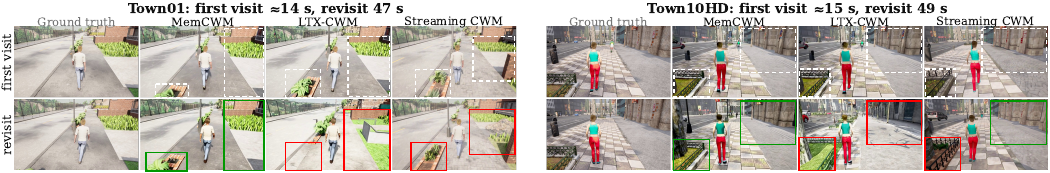}
\caption{\textbf{First visit and revisit, each model against itself.} Illustrative examples from two development walks
(held-out examples chosen from geometry alone: \cref{fig:gallery-test}), which return to a place about 30\,s later,
facing the same way. Our renderer keeps what it drew; the same renderer without memory (LTX-CWM) and \scwm, with 8 and 4\,s of history,
redraw it. Each column's first visit is taken within 2\,s to match its revisit view; ground truth is the target. \whiteshadow{Dashed white}: a region at the first visit; \textcolor{boxgreen}{green}: kept at the revisit; \textcolor{boxred}{red}: redrawn.}
\label{fig:teaser}
\end{figure}

\section{Introduction}\label{sec:intro}

A world model should keep its world consistent while an observer moves through it: a street the camera leaves and
later returns to should come back with the same shopfronts, trees and paving. For video world models this is hard,
because the only record of what a place looked like is the video the model itself generated, and a model that
generates a long video cannot keep all of it in view.

Code world models~\citep{chen2026cwm} divide the problem in two. A coding agent keeps the world as executable state,
and a video model renders that state into frames. The two meet in a \emph{proxy}, a coarse, deterministic rendering of
the state as per-frame depth and semantic classes. The proxy specifies coarse scene geometry and leaves appearance to
the renderer. This split creates an asymmetry: structure persists in executable code, while appearance exists only
in the generated frames, so a world can stay consistent in structure while its look drifts.

Whether it renders in overlapping offline windows~\citep{chen2026cwm} or causally, chunk by chunk, as interactive use
requires~\citep{liao2026streamingcwm,wang2026cwm2}, a video renderer conditions on a window of a few seconds, and
whatever it drew before that window is gone. When the camera returns, the code still holds the geometry of the place,
but nothing holds its appearance: a facade that was red brick can come back grey, a lawn can come back as paving. On the out-and-back walks
we study, a region is out of view for up to 20\,s before the camera returns (\cref{sec:benchmark}), several times such
a window.

The usual remedy is a memory that outlives the window: past frames retrieved into the
context~\citep{xiao2025worldmem,yu2025contextasmemory,liao2026memorizon}, or past content lifted to 3D with estimated
depth and poses~\citep{ren2025gen3c,qian2026matrixgame35,mosaicmem2026}. Both must first establish correspondence
between past and present views, by attention or from estimated geometry. A code world model is in a different position:
its geometry is part of the world state, compiled into every proxy frame, and the camera of every frame is known
exactly. The missing appearance state can be retrieved with the structure the code already keeps: for a sliding window,
forgetting is a matter of time; with the geometry in the code, remembering becomes a matter of finding the right place.
We ask how little has to be added
for that: no reconstructed geometry, no wider context, and memory only on surfaces absent from the recent
frames.

\paragraph{\model.}
We build a renderer that reads its own past through the proxy. It stores keyframes of the video it
generates. For each pixel of the frame being rendered, it lifts the pixel to 3D with the current proxy depth, projects
it into the stored keyframes, and keeps the colour where a keyframe saw the same surface. The colours are composited
onto the proxy and given to the renderer through the reference channel it already reads, so memory adds no attention
tokens, no trainable module and no per-scene optimization. A revisit gate shows memory only on surfaces that have left the
model's recent past, or that the recent frames saw only from much farther, and leaves first visits to the renderer.

\paragraph{Measuring memory.}
Existing memory benchmarks generate from a single image, so they can ask whether a return resembles the first visit
but not whether either is right. We render \dataset with the pipeline of our training data, on new seeds, with ground
truth for both visits, and score each return against ground truth and against the model's own first visit.

\paragraph{Results.}
On held-out \dataset clips, memory lowers our renderer's LPIPS to its own first visits from .542 to .474
(\scwm: .579) at 8\% extra cost and keeps it the closest to ground truth (\cref{tab:memory}). On walks round a block it
restores the close view the renderer drew two minutes earlier (\cref{tab:longterm}); it
survives much coarser geometry (\cref{tab:ablation}) and gains as much in Unreal Engine scenes (\cref{tab:transfer}).

\paragraph{Contributions.}
\begin{enumerate}[label=(\roman*),leftmargin=*,itemsep=1pt]
  \item \textbf{Proxy-anchored appearance memory over minutes.} We recover previously generated appearance through the
        persistent structural state of a code world model, without estimating scene geometry or optimising a separate 3D
        representation, and keep it usable over a stream of minutes: what to read is retrieved by voting on a voxel map,
        which keeps the read near one second per segment on two-minute takes (\cref{sec:memory}).
  \item \textbf{A causal renderer trained to read its own memory.} A four-step causal renderer is trained on its own
        memory-conditioned rollouts, with memory composited into the reference it already reads: no additional
        attention tokens or trainable modules (\cref{sec:train-mem,sec:renderer}).
  \item \textbf{A ground-truth revisit evaluation.} \dataset scores returns against ground truth for both visits and
        against the model's own first visit, with how long each surface was actually out of view, for proxy- and
        camera-conditioned models on the same trajectories (\cref{sec:benchmark}).
\end{enumerate}

\section{Related Work}\label{sec:related}

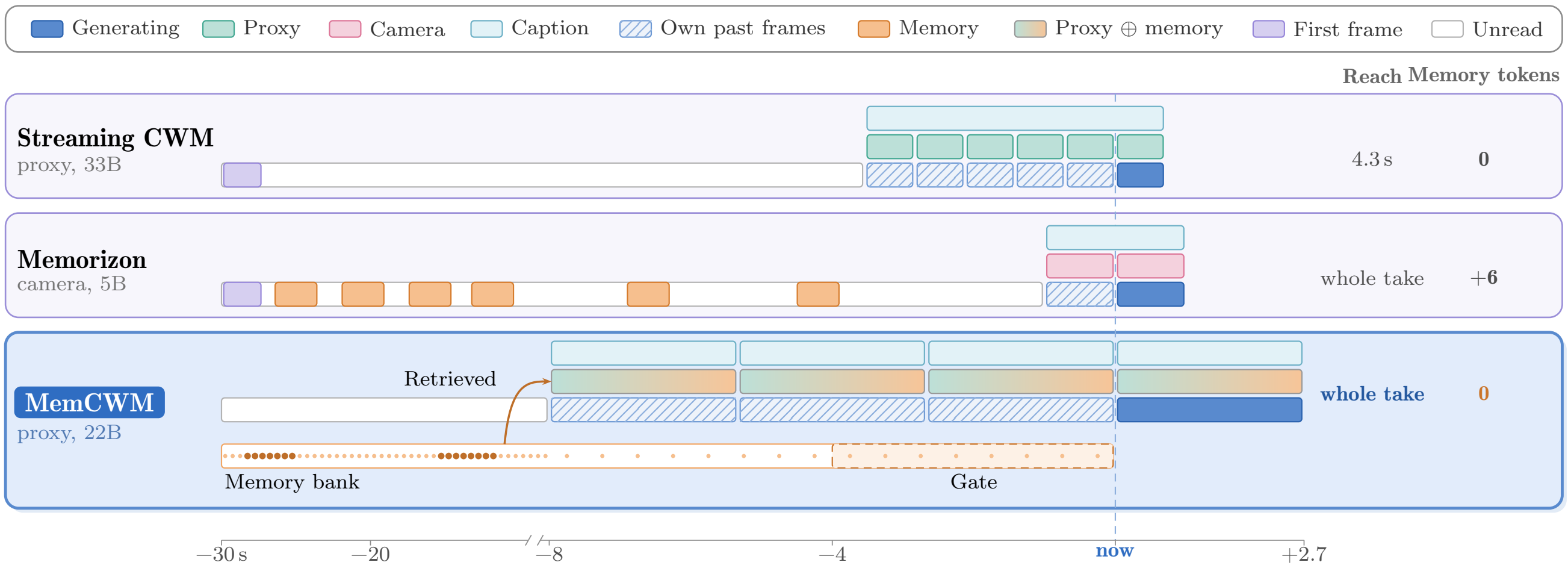
\begin{figure}[t]
\centering
\resizebox{\linewidth}{!}{\definecolor{cwmProxy}{HTML}{2E9E86}\definecolor{cwmMem}{HTML}{EE8A32}\definecolor{cwmCam}{HTML}{D9668C}\definecolor{cwmNew}{HTML}{2F6DC2}\definecolor{cwmAnc}{HTML}{8C7BD6}\definecolor{cwmOurs}{HTML}{24589F}
\definecolor{cwmCapF}{HTML}{E2F2F7}\definecolor{cwmCapD}{HTML}{6DB0C6}\definecolor{tO}{HTML}{E2ECFB}
\definecolor{tB}{HTML}{E6EFFB}\definecolor{bB}{HTML}{8DAEDF}\definecolor{tW}{HTML}{F7F6FC}\definecolor{bW}{HTML}{9A8ED8}
\begin{tikzpicture}[
  font=\rmfamily\scriptsize,
  declare function={xs(\s)=(\s<-8)*((\s+30)*0.2)+(\s>=-8)*(4.4+(\s+8)*0.95);},
  blk/.style={rounded corners=1.2pt, line width=0.5pt},
  captx/.style={blk, draw=cwmCapD, fill=cwmCapF},
  prx/.style={blk, draw=cwmProxy!90, fill=cwmProxy!32},
  pxm/.style={blk, draw=black!40, left color=cwmProxy!32, right color=cwmMem!50},
  cam/.style={blk, draw=cwmCam!90, fill=cwmCam!30},
  hist/.style={blk, draw=cwmNew!70, fill=cwmNew!8},
  hatch/.style={pattern=north east lines, pattern color=cwmNew!55},
  new/.style={blk, draw=cwmNew!90!black, fill=cwmNew!80},
  anc/.style={blk, draw=cwmAnc!90, fill=cwmAnc!36},
  ret/.style={blk, draw=cwmMem!90!black, fill=cwmMem!55},
  past/.style={blk, draw=black!30, fill=white},
  name/.style={font=\rmfamily\small\bfseries, anchor=west, inner sep=0pt},
  sub/.style={font=\rmfamily\scriptsize, text=black!55, anchor=west, inner sep=0pt},
  lab/.style={font=\rmfamily\scriptsize, text=black!70, inner sep=1pt},
]
\def\rh{0.32}   % row height
\def\g{0.03}    % gap between chunks
\def\L{-2.75}   % left edge of the name column
\def\R{14.7}    % left edge of the summary column
\def\E{18.0}    % right edge
\newcommand{\chunk}[5]{%
  \path[#4] ({xs(#1)+\g},#3) rectangle ({xs(#2)-\g},#3+\rh);%
  \node[inner sep=0pt] at ({(xs(#1)+xs(#2))/2},#3+\rh/2) {#5};}
\newcommand{\hchunk}[4]{%
  \path[hist] ({xs(#1)+\g},#3) rectangle ({xs(#2)-\g},#3+\rh);%
  \path[hatch] ({xs(#1)+\g},#3) rectangle ({xs(#2)-\g},#3+\rh);%
  \if\relax\detokenize{#4}\relax\else
  \node[inner sep=1.2pt, fill=white, fill opacity=0.9, text opacity=1, rounded corners=1pt] at ({(xs(#1)+xs(#2))/2},#3+\rh/2) {#4};\fi}
\newcommand{\pastband}[2]{\path[past] ({xs(-30)},#1) rectangle ({xs(#2)-\g},#1+\rh);}   % row, start of the window

\path[draw=black!45, fill=white, line width=0.6pt, rounded corners=5pt] (\L-0.15,6.0) rectangle (\E,6.62);
\newcommand{\leg}[3]{\path[#2] (#1,6.2) rectangle ++(0.42,0.22); #3}
\leg{-2.55}{new}{\node[lab, anchor=west, text=black!80] at (-2.05,6.31) {Generating};}
\leg{-0.25}{prx}{\node[lab, anchor=west, text=black!80] at (0.25,6.31) {Proxy};}
\leg{1.45}{cam}{\node[lab, anchor=west, text=black!80] at (1.95,6.31) {Camera};}
\leg{3.35}{captx}{\node[lab, anchor=west, text=black!80] at (3.85,6.31) {Caption};}
\path[hist] (5.35,6.2) rectangle ++(0.42,0.22); \path[hatch] (5.35,6.2) rectangle ++(0.42,0.22);
\node[lab, anchor=west, text=black!80] at (5.85,6.31) {Own past frames};
\leg{8.55}{ret}{\node[lab, anchor=west, text=black!80] at (9.05,6.31) {Memory};}
\leg{10.65}{pxm}{\node[lab, anchor=west, text=black!80] at (11.15,6.31) {Proxy $\oplus$ memory};}
\leg{13.85}{anc}{\node[lab, anchor=west, text=black!80] at (14.35,6.31) {First frame};}
\path[past] (16.25,6.2) rectangle ++(0.42,0.22); \node[lab, anchor=west, text=black!80] at (16.75,6.31) {Unread};

\path[fill=tW, draw=bW, line width=0.6pt, rounded corners=5pt] (\L-0.15,4.04) rectangle (\E,5.44);
\path[fill=tW, draw=bW, line width=0.6pt, rounded corners=5pt] (\L-0.15,2.44) rectangle (\E,3.84);
\path[fill=cwmNew!14, rounded corners=5pt] (\L-0.15+0.06,-0.12-0.06) rectangle (\E+0.06,2.24-0.06);   % soft offset shadow
\path[fill=tO, draw=cwmNew!80, line width=1.1pt, rounded corners=5pt] (\L-0.15,-0.12) rectangle (\E,2.24);
\node[lab, font=\rmfamily\scriptsize\bfseries, text=black!60] at (\R+0.75,5.68) {Reach}; \node[lab, font=\rmfamily\scriptsize\bfseries, text=black!60] at (\R+2.25,5.68) {Memory tokens};
\draw[cwmNew!55, densely dashed, line width=0.5pt] ({xs(0)},5.44) -- ({xs(0)},-0.55);
\draw[black!45, line width=0.4pt] ({xs(-30)},-0.55) -- ({xs(2.667)},-0.55);
\foreach \s/\l in {-30/{\textminus30\,s}, -20/{\textminus20}, -8/{\textminus8}, -4/{\textminus4}, 0/{\textcolor{cwmNew}{\textbf{now}}}, 2.667/{+2.7}} {
  \draw[black!45] ({xs(\s)},-0.55) -- ({xs(\s)},-0.62); \node[lab, below] at ({xs(\s)},-0.60) {\l};}
\draw[white, line width=1.6pt] ({xs(-9.4)},-0.55) -- ({xs(-8.6)},-0.55);
\draw[black!45] ({xs(-9.4)-0.04},-0.62) -- ({xs(-9.4)+0.04},-0.48) ({xs(-8.6)-0.04},-0.62) -- ({xs(-8.6)+0.04},-0.48);

\node[name] at (\L,4.82) {\scwm}; \node[sub] at (\L,4.47) {proxy, 33B};
\pastband{4.19}{-3.54}
\chunk{-3.54}{0.71}{4.95}{captx}{}
\foreach \k in {0,...,5} {\pgfmathsetmacro{\a}{-3.54+0.708*\k}\pgfmathsetmacro{\b}{\a+0.708}\chunk{\a}{\b}{4.57}{prx}{}}
\chunk{-30}{-27.2}{4.19}{anc}{}
\foreach \k in {0,...,4} {\pgfmathsetmacro{\a}{-3.54+0.708*\k}\pgfmathsetmacro{\b}{\a+0.708}\hchunk{\a}{\b}{4.19}{}}
\chunk{0}{0.71}{4.19}{new}{}
\node[lab] at (\R+0.75,4.57) {4.3\,s}; \node[lab, font=\rmfamily\scriptsize\bfseries] at (\R+2.25,4.57) {0};

\node[name] at (\L,3.22) {Memorizon}; \node[sub] at (\L,2.87) {camera, 5B};
\pastband{2.59}{-1}
\chunk{-1}{1}{3.35}{captx}{}
\chunk{-1}{0}{2.97}{cam}{} \chunk{0}{1}{2.97}{cam}{}
\chunk{-30}{-27.2}{2.59}{anc}{}
\foreach \s in {-25, -20.5, -16, -11.8, -6.6, -4.2} \path[ret] ({xs(\s)-0.28},2.59) rectangle ({xs(\s)+0.28},2.59+\rh);
\hchunk{-1}{0}{2.59}{}
\chunk{0}{1}{2.59}{new}{}
\node[lab] at (\R+0.75,2.97) {whole take}; \node[lab, font=\rmfamily\scriptsize\bfseries] at (\R+2.25,2.97) {+6};

\node[name, fill=cwmNew, text=white, rounded corners=2.5pt, inner xsep=4pt, inner ysep=2.6pt] at (\L-0.04,1.3) {\model}; \node[sub, text=cwmOurs!80] at (\L,0.88) {proxy, 22B};
\pastband{1.04}{-8}
\foreach \k in {0,...,3} {\pgfmathsetmacro{\a}{-8+2.667*\k}\pgfmathsetmacro{\b}{\a+2.667}\chunk{\a}{\b}{1.8}{captx}{}}
\foreach \k in {0,...,3} {\pgfmathsetmacro{\a}{-8+2.667*\k}\pgfmathsetmacro{\b}{\a+2.667}\chunk{\a}{\b}{1.42}{pxm}{}}
\foreach \k in {0,...,2} {\pgfmathsetmacro{\a}{-8+2.667*\k}\pgfmathsetmacro{\b}{\a+2.667}\hchunk{\a}{\b}{1.04}{}}
\chunk{0}{2.667}{1.04}{new}{}
\path[blk, draw=cwmMem!75, fill=white] ({xs(-30)},0.42) rectangle ({xs(0)-\g},0.42+\rh);
\path[draw=cwmMem!85!black, densely dashed, line width=0.5pt, fill=cwmMem!12, rounded corners=1.2pt] ({xs(-4)},0.42) rectangle ({xs(0)-\g},0.42+\rh);
\foreach \k in {0,...,59} \fill[cwmMem!55] ({xs(-29.75+0.5*\k)},0.42+\rh/2) circle (0.8pt);
\foreach \k in {3,...,9} \fill[cwmMem!80!black] ({xs(-29.75+0.5*\k)},0.42+\rh/2) circle (1.25pt);
\foreach \k in {29,...,36} \fill[cwmMem!80!black] ({xs(-29.75+0.5*\k)},0.42+\rh/2) circle (1.25pt);
\node[lab, anchor=north west, text=black] at ({xs(-30)},0.38) {Memory bank};
\node[lab, anchor=north, text=black] at ({(xs(-4)+xs(0))/2},0.38) {Gate};
\draw[-{Stealth[length=3.5pt]}, cwmMem!80!black, line width=0.8pt] ({xs(-11)},0.42+\rh)
  .. controls ({xs(-10.6)},1.55) and ({xs(-9.5)},1.58) .. ({xs(-8)+0.03},1.42+\rh/2);
\node[lab, text=black, anchor=east] at ({xs(-11.3)},1.62) {Retrieved};
\node[lab, text=cwmOurs, font=\rmfamily\scriptsize\bfseries] at (\R+0.75,1.42) {whole take}; \node[lab, text=cwmMem!85!black, font=\rmfamily\scriptsize\bfseries] at (\R+2.25,1.42) {0};
\end{tikzpicture}}
\caption{\textbf{What each model reads} when generating the chunk 30\,s into a take. Only \model reads the whole take
without extra tokens: retrieved memory enters through the proxy reference.}
\label{fig:input-span}
\end{figure}

\paragraph{Code world models and proxy renderers.}
Code World Model~\citep{chen2026cwm} renders a depth and semantic proxy in offline windows;
\scwm~\citep{liao2026streamingcwm} makes it causal and four-step. Invoker-Render (CWM~2.0~\citep{wang2026cwm2}),
SolarRenderer~\citep{fang2026solarrenderer} and ContextRenderer~\citep{wang2026contextrenderer} stream several proxy
families with sinks and sliding or compressed histories; Matrix-Game~4.0~\citep{zhang2026matrixgame4},
AlayaRenderer-Flash~\citep{lin2026alayaflash} and Proxy2World~\citep{xu2026proxy2world} render game proxies, engine
G-buffers and low-poly depth. None keeps appearance beyond what its window, sinks or compressed history retain.

\paragraph{Memory in video world models.}
\emph{Selection} memories put past frames back into the context, chosen by view overlap or
co-visibility~\citep{xiao2025worldmem,yu2025contextasmemory,liao2026memorizon} or by a learned
query~\citep{yu2026memlearner}; attention must find the correspondence, and every frame costs context
(\cref{fig:input-span}). \emph{Reconstruction} memories lift past content to 3D with estimated geometry: point
caches~\citep{ren2025gen3c}, reprojected latents or positional
encodings~\citep{qian2026matrixgame35,mosaicmem2026,ucm2026,pefield4d2026,glimpse2026} or implicit 3D
states~\citep{yu2026worldcrafter}. Paintress (Eidetic CWM~\citep{tian2026eidetic}) fits a 3D Gaussian map to a code world model's
generated frames, re-optimised for every window. Closest in mechanism among them, world-consistent video-to-video
synthesis~\citep{mallya2020wcvid2vid} renders a guidance image from earlier generated colours on a structure-from-motion
point cloud. We read the same kind of guidance through geometry the world state already holds, into the reference a
diffusion renderer already reads: nothing is estimated or optimised.

\paragraph{Memory with known geometry.}
In concurrent work, CoDeR~\citep{fang2026coder} also registers generated appearance on a code world model's geometry,
composited into the condition of its next offline window; Mallea~\citep{liu2026mallea} keeps the generated textures of
code-defined objects, reprojected by depth and invalidated when an object's state changes. Closing the Loop~\citep{ma2026closingloop} uses engine poses and depth for training-free revisits,
returning a past chunk to the key--value cache. Developed independently, our memory serves a causal stream of minutes:
what to read is retrieved from a growing bank, the renderer, trained on its own rollouts, reads what it drew itself,
and we evaluate its temporal reach, cost and failure modes against ground-truth revisits, which CoDeR and Mallea show only qualitatively. Revisit metrics compare a return's two ends by correlation over controls~\citep{liao2026memorizon}, region LPIPS~\citep{tian2026eidetic} or multi-view
consistency~\citep{asim2025met3r}; single-image benchmarks~\citep{r2mbench2026} measure only self-consistency. Proxy-guided benchmarks score adherence with VLM judges~\citep{tang2026proxygenbench} or entity boxes, CWM scoring
lowest on reappearance~\citep{huang2026prowbench}; ours adds ground truth for both visits.

\section{Method}\label{sec:method}

\begin{figure}[t]
\centering
\resizebox{\linewidth}{!}{\input{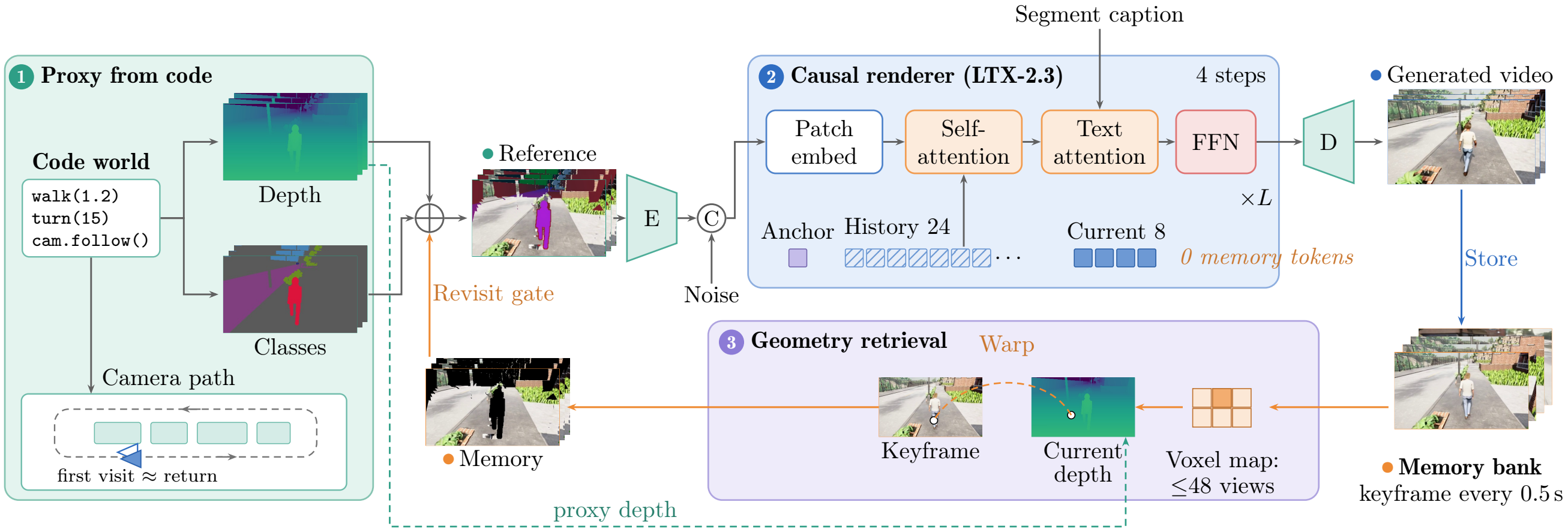}}
\caption{\textbf{Pipeline overview.} The code world compiles into a proxy that fixes structure. Generated keyframes
are stored in a memory bank; a voxel map retrieves those that saw the current surfaces, and the proxy depth warps them into
the current view. Behind a revisit gate, memory is composited onto the proxy as the reference: no memory tokens.}
\label{fig:overview}
\end{figure}

\subsection{Problem setup}\label{sec:setup}
For every frame $t$, the world state compiles into a proxy $P_t=(D_t,S_t)$ and a camera $C_t=(K,R_t,\bm{t}_t)$. $D_t$
is metric first-surface depth and $S_t$ a semantic-ID map in the eight-class CWM vocabulary~\citep{chen2026cwm}, both
at $336\times192$, encoded as in CWM as a three-channel DUV image of depth and class. A caption describes the protagonist, the scene
and the actions, and the video starts from an image $I_0$. The renderer conditions on the proxy, the captions and a
bounded window of its own past frames. The proxy carries the world's structure at every frame; the appearance of a
surface exists only in the frames the renderer drew, and revisit consistency asks that a surface which leaves the
renderer's window is drawn as before when it reappears. Our renderer is causal, but memory does not depend on it.

\subsection{Proxy-anchored appearance memory}\label{sec:memory}
\paragraph{Store.}
Every 0.5\,s of the generated video, we store the frame as a keyframe, with its proxy depth, classes and camera. The
geometry needed to read it back is already part of the world state. What is stored is whatever the renderer drew,
including details that no proxy describes, such as textures, patterns or a planter the code never placed
(\cref{fig:memory}). Once drawn, these become part of the world: the code keeps its structure, the memory bank keeps how
the renderer chose to fill it.

\paragraph{Read.}
To render frame $t$, each target pixel $\bm{u}$ is lifted to world space with the target's own proxy depth and projected
into a stored keyframe $j$:
\begin{equation}
  \bm{X} = R_t^{\top}\!\big(D_t(\bm{u})\,K^{-1}\tilde{\bm{u}} - \bm{t}_t\big),\qquad
  \tilde{\bm{u}}_j \simeq K\,(R_j\bm{X}+\bm{t}_j),\qquad z_j=[R_j\bm{X}+\bm{t}_j]_z .
\end{equation}
The keyframe's colour at $\bm{u}_j$ is kept only if the keyframe saw the same surface,
$|D_j(\bm{u}_j)-z_j| < 0.05\,z_j + 0.15$\,m, and a surface of the same kind. Static surfaces are read this way. A
vehicle pixel must land on a vehicle at the same depth, so a car that has driven away fails the test, unless another
vehicle now stands in its place; the identities the world state keeps would close this gap (\cref{sec:conclusion}).
Sky is looked up by viewing direction, and people and animals are never stored. Among qualifying keyframes, the colour
comes from the earliest one that saw the surface at adequate resolution (no farther than $1.25\times$ the closest
view), so the first rendering of a place is kept; overwriting it at every pass copies copies and compounds their errors
(\cref{sec:appendix-impl}). Backward warping gives a dense read without the holes of forward
splatting.

\paragraph{Retrieval.}
Testing every stored keyframe would slow the read as the take grows, yet at loop returns 4--9 of 200--300 keyframes
give 90\% of the memory pixels. Each keyframe is filed once in a voxel map; before a segment, every cell its pixels
fall in votes for the two keyframes the read would use there, the earliest adequate and the closest, and the read runs
on the 48 most voted and the recent ones.

\paragraph{Revisit gate.}
Memory should bring back what has left the recent frames, not overwrite what they still show. It is shown only on
surfaces absent from the last 4\,s of generated frames, or seen by an old keyframe from much closer ($<0.7\times$ the current
distance), and only on segments where at least 15\% of the pixels qualify. Elsewhere the renderer's recent frames,
fresher than any keyframe, stay in charge.

\subsection{Memory in the reference}\label{sec:train-mem}
\paragraph{Composite.}
The memory colours $\bm{m}_t$ and their mask $M_t$ are composited onto the proxy,
\begin{equation}
  \mathrm{Ref}_t = M_t\odot \bm{m}_t + (1-M_t)\odot \mathrm{DUV}(P_t),
\end{equation}
and this video replaces the plain DUV reference. Memory thus adds no attention tokens or trainable modules: it travels through the
attention the renderer already spends on the proxy.

\paragraph{Mixed-reference training.}
The renderer learns one general skill: where the reference shows real colours, keep them; where it shows the proxy,
render. Training memory is read with the rules of inference, from ground-truth frames in the bidirectional and causal
stages (\cref{tab:impl}) and from the student's own frames in distillation.

\paragraph{Caption independence.}
Only the bidirectional renderer, when it first learns to read memory, gets a caption sentence announcing the new kind of
reference (\cref{sec:appendix-train}). The causal renderer is trained and run without it, on captions of the scene and
the actions only, so text stays free to say what memory cannot, such as how long ago a place was seen.

\subsection{Causal four-step renderer}\label{sec:renderer}
We build on LTX-2.3, the 22B release of the LTX-2 video diffusion transformer~\citep{hacohen2026ltx2,hacohen2024ltx}, and render at
$672\times384$ and 24\,fps. The reference enters through LTX-2's in-context channel, its tokens joining the attention
sequence at timestep zero with the target's RoPE positions, so the architecture is unchanged.\label{sec:bidir}
A rank-128 LoRA first learns to render the proxy bidirectionally, then to read memory.\label{sec:causal} It is then
fused, and the full transformer is fine-tuned to generate segment by segment: a segment is 8 latents (2.67\,s) with its
own caption, under a block-causal mask, with a history noised in training as at inference, where each segment reads a
key--value cache of the reference and of the last 24 latents (8\,s); full fine-tuning and this exact match were
decisive (\cref{sec:appendix-dev}).\label{sec:dmd} Distribution matching distillation on the student's own
rollouts~\citep{yin2024dmd,yin2025causvid,huang2025selfforcing}, with memory painted from the rollout's frames, gives a
four-step student without guidance, selected on validation takes before any test run.\label{sec:data} Training uses
357 re-rendered \scwm training clips~\citep{liao2026streamingcwm} (CARLA~\citep{dosovitskiy2017carla}, 3.9\,h of
walks) with the coarse proxy a coding agent would write, not CARLA's depth
(\cref{sec:appendix-train}).

\section{Experiments}\label{sec:experiments}

\subsection{Evaluation data and metrics}\label{sec:benchmark}
Memory benchmarks for world models generate from a single image along a camera path~\citep{r2mbench2026,tian2026eidetic},
with no ground truth for either visit and no proxy. We therefore render \dataset, with ground truth for both visits.

\paragraph{Data.}
\dataset is rendered with the unmodified Streaming CWM data pipeline~\citep{liao2026streamingcwm} that produced our
training clips, on new seeds disjoint from training and validation: 48 clips of 38.9\,s (12 per town), \dataset-long with 30
one-minute clips, and a loop set of 18 walks of 165\,s round a block, whose returns come after up to 129\,s. Each clip has ground truth, the coarse and fine proxies, cameras and captions. Return pairs are computed from ground-truth geometry and frozen before any
model runs: a frame $j$ that sees at least 30\% of an earlier frame $i$'s static surface again after at least 5\,s in
which less than 5\% of it was visible (the \emph{absence}). This gives 365 pairs (378 on \dataset-long), 99 of them
close-pose (within 2\,m and 20\textdegree). Out-and-back walks keep part of a region in view on the way back, so
absences stay below 21\,s even when the two visits are a minute apart (\cref{sec:appendix-absence}); 189 of the 365
pairs return after the surface has left our renderer's 8\,s history. Details are in \cref{sec:appendix-bench}.

\paragraph{Metrics.}
Every model renders the whole clip and is scored at $672\times384$, frames matched by timestamp, on the
region every model covers and on static surfaces (sky, people, animals and vehicles masked). \textbf{Fidelity} scores the revisit frame $j$ against ground truth (PSNR,
LPIPS~\citep{zhang2018lpips}): is the return right? \textbf{Consistency} backward-warps the model's first visit $i$
into view $j$ through ground-truth depth and cameras, with an occlusion test, and compares it with its frame $j$: does
the return match what the model drew before, right or not? \textbf{Revisit} and \textbf{Gain}~\citep{liao2026memorizon},
on close-pose pairs, are the correlation of frames $i$ and $j$ and its excess over control pairs with the same gap and
no co-visibility. Scores are averaged over a clip's pairs, then over clips, with bootstrap intervals over clips; degenerate outputs (a frozen first frame, shuffled frames) score as they should
(\cref{sec:appendix-sanity}).

\subsection{Baselines and inputs}
\paragraph{Baselines.}
We run one released model from each memory family, with its own weights and sampler. Three are proxy renderers whose
only memory is their window: \scwm~\citep{liao2026streamingcwm}, the closest comparison, trained on the CARLA clips
whose manifest our training set re-renders; Invoker-Render~\citep{wang2026cwm2}, the strongest released renderer of the CWM line (assumed decoder,
reconstructed system prompt; \cref{sec:appendix-baselines}); and
Matrix-Game~4.0~\citep{zhang2026matrixgame4}, which renders a game engine's low-poly proxy and is used zero-shot, since
it ships one model per game. Two are camera-conditioned models with memory, given $I_0$, the cameras and the caption:
Memorizon~\citep{liao2026memorizon}, which retrieves past frames, and Matrix-Game~3.5~\citep{qian2026matrixgame35},
which reprojects patches with estimated depth. They test whether memory on estimated geometry can replace the proxy.

\paragraph{Inputs.}
Every model receives the same world state in the encoding it was trained on: CWM-family models the eight-class coarse
proxy and their own caption format, Matrix-Game~4.0 the same proxy in its low-poly style, camera-only models the
cameras. Captions are matched only between ours and LTX-CWM: written from the first five seconds, with the protagonist's
actions from the world state; baselines get a caption of frame 0 in their own format. Other choices were made on validation clips, at most four settings per model
(\cref{sec:appendix-baselines}), and every model renders each clip from frame 0 in one pass. Ours is the selected
four-step student; we also report its 30-step teacher and \emph{LTX-CWM}, the same renderer with memory off.

\subsection{Revisit consistency}\label{sec:main}
\begin{table}[t]
\centering\small
\caption{\textbf{Memory on revisits, \dataset} (365 return pairs on 48 clips, 358 with valid pixels in the region every
model covers; static surfaces; every model renders the whole clip). Fidelity: the revisit against ground truth; consistency: the revisit against the model's own first visit,
warped by ground-truth geometry, overall and by actual absence, within or beyond our renderer's 8\,s history. Grey: camera
input. Revisit and Gain on the 99 close-pose pairs. Means over clips; ours and LTX-CWM: three seeds (s.d.\ $\leq$.004). Bold: best.}
\label{tab:memory}
\setlength{\tabcolsep}{3.6pt}
\begin{tabularx}{\linewidth}{@{}l *{8}{>{\centering\arraybackslash}X}@{}}
\toprule
& & \multicolumn{2}{c}{Fidelity} & \multicolumn{3}{c}{Consistency LPIPS$\downarrow$} & \multicolumn{2}{c}{Close-pose}\\
\cmidrule(lr){3-4}\cmidrule(lr){5-7}\cmidrule(lr){8-9}
Method & Input & PSNR$\uparrow$ & LPIPS$\downarrow$ & all & $<$8\,s & $\geq$8\,s & Revisit$\uparrow$ & Gain$\uparrow$\\
\midrule
\scwm & proxy & 15.48 & .517 & .579 & .533 & .631 & .56 & .44 \\
Invoker-Render & proxy & 14.21 & .544 & .536 & .487 & .595 & .57 & .43 \\
Matrix-Game 4.0 & proxy & 10.10 & .666 & .585 & .591 & .578 & .32 & .22 \\
\leavevmode\color{gray}Memorizon & \textcolor{gray}{camera} & \textcolor{gray}{11.81} & \textcolor{gray}{.681} & \textcolor{gray}{.649} & \textcolor{gray}{.636} & \textcolor{gray}{.675} & \textcolor{gray}{.42} & \textcolor{gray}{.17} \\
\leavevmode\color{gray}Matrix-Game 3.5 & \textcolor{gray}{camera} & \textcolor{gray}{12.69} & \textcolor{gray}{.666} & \textcolor{gray}{.611} & \textcolor{gray}{.564} & \textcolor{gray}{.667} & \textcolor{gray}{.51} & \textcolor{gray}{.44} \\
\midrule
\HL\model (4 steps) & proxy & \HL 16.01 & \HL\textbf{.426} & \HL\textbf{.474} & \HL\textbf{.401} & \HL\textbf{.560} & \HL\textbf{.72} & \HL .61 \\
\model teacher (30 steps) & proxy & \textbf{16.17} & .447 & .490 & .419 & .573 & .71 & \textbf{.62} \\
LTX-CWM (no memory) & proxy & 15.17 & .462 & .542 & .487 & .610 & .64 & .52 \\
\midrule
Ground truth (reference) & -- & -- & -- & .336 & .275 & .413 & .77 & .68 \\
\bottomrule
\end{tabularx}
\end{table}

Memory makes our renderer the most consistent with its own first visits and the closest to ground truth
(\cref{tab:memory}): consistency LPIPS falls from .542 for the same renderer without memory to .474, against .579 for
\scwm. The gain holds within the 8\,s history (.487 to .401) and beyond it (.610 to .560), on 46 of 48 clips over three
seeds (.067, 95\% interval [.051, .086]). Invoker-Render, the strongest released proxy renderer, matches ours without
memory (.536); camera-conditioned models, whose memory rests on estimated geometry, stay far behind, though their inputs and
backbones also differ.

\subsection{Temporal reach}\label{sec:reach}
\begin{table}[t]
\begin{minipage}[t]{0.585\linewidth}\vspace{0pt}\footnotesize
\caption{\textbf{Long absences.} Consistency LPIPS without and with memory, paired gain and 95\%
interval over clips (improved/scored, or scored). Takes of 39, 60, 165\,s. Point age: time since a pixel's surface
was last seen. Pixels given memory: read from keyframes of median age 119\,s (a source age, not an absence).}
\label{tab:longterm}
\centering
\setlength{\tabcolsep}{3.6pt}
\begin{tabular}[t]{@{}l c c c c@{}}
\toprule
Set & No mem. & Ours & Gain [95\% int.] & Clips \\
\midrule
\dataset & .542 & \textbf{.474} & .067 [.051, .086] & 46/48 \\
\dataset-long & .534 & \textbf{.405} & .130 [.107, .152] & 30/30 \\
Loop & .634 & \textbf{.521} & .113 [.094, .137] & 18/18 \\
\quad absent 30--60\,s & .634 & \textbf{.512} & .122 [.082, .192] & 4 \\
\quad absent 60--90\,s & .651 & \textbf{.566} & .085 [.047, .125] & 13 \\
\quad absent $\geq$90\,s & .617 & \textbf{.497} & .121 [.103, .140] & 14 \\
\midrule
Point age 8--16\,s & .554 & \textbf{.501} & .053 [.029, .084] & 42 \\
Point age $\geq$16\,s & .600 & \textbf{.550} & .049 [.030, .071] & 40 \\
Loop, pixels given memory & .638 & \textbf{.509} & .128 [.109, .152] & 18 \\
\bottomrule
\end{tabular}\\[8pt]
\includegraphics[width=0.9\linewidth]{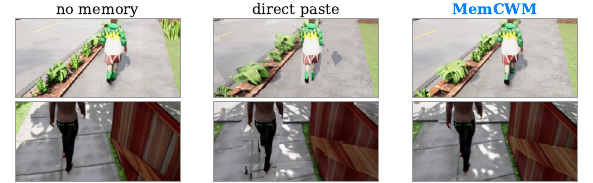}
\addtocounter{figure}{1}% Fig. 4 sits in the right column but is referenced first
\captionof{figure}{\textbf{Pasting memory instead of rendering it} (test revisits, crops): pasting tears surfaces and the
protagonist's legs at memory edges; our renderer integrates the same memory (more in \cref{fig:paste}).}
\label{fig:paste-main}
\end{minipage}\hfill
\begin{minipage}[t]{0.385\linewidth}\vspace{0pt}\footnotesize
\addtocounter{figure}{-2}%
\captionof{figure}{\textbf{Quality and cost.} (a) Consistency (\cref{tab:memory}) against GPU-seconds per second of
video, decoding included; filled: proxy input, open: camera; *LTX-CWM plus its extra time. (b) Read per segment, loop walks.}
\label{fig:qc}
\centering
\includegraphics[width=\linewidth]{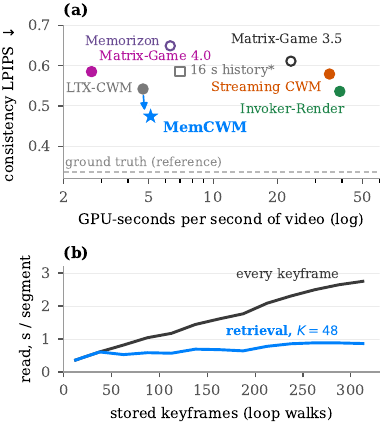}
\addtocounter{figure}{1}%
\end{minipage}
\end{table}

On \dataset absences stay below 21\,s (\cref{sec:benchmark}). For longer ones we render 18
walks of 165\,s that loop once round a block (978 return pairs, absences up to 129\,s, median 82\,s). Memory improves
consistency on every clip of the one-minute and loop sets (\cref{tab:longterm}) and raises Revisit on the loops from .37
to .63. The gain stays as large at the longest absences we measure (.122 at 30--60\,s, .121 at 90\,s or more; the bins follow
the blocks, so this is no controlled test of time), and on \dataset it stays positive at every age of surface points we bin. What a loop's return needs is resolution as much
as time: 95\% of the pixels scored at a return were last seen less than 4\,s earlier, but from afar, as the start comes
back into view, so the history holds only a distant view; memory supplies the close view drawn on the first pass, from
keyframes 119\,s old on median. A recent view is not a
remembered appearance; with the geometry in the code, recalling the right one is a lookup in space. On the one-minute set memory also leads every baseline (.405, against .522 at best;
\cref{tab:long}).

\subsection{Cost}\label{sec:cost}
On \dataset's 39\,s takes, memory adds 8\% to the end-to-end time per frame (0.211 against 0.195\,s, eight clips, one A100,
shared decoding included) and 1.3\,GiB, as throughput rather than latency, and no attention tokens; at about a seventh of the
GPU time of \scwm and Invoker-Render, our renderer is the most consistent (\cref{fig:qc}a). Reading every stored
keyframe grows with the take, to 2.6\,s per segment after two minutes (\cref{fig:qc}b). Retrieval keeps it near 1\,s
(0.96\,s past 250 keyframes): replayed, it fills 99.6\% of the full read's memory pixels, 98.8\% from the same keyframe, and
on the 18 loop walks it gives consistency .524 against .521 for the full read (.003 [$-$.002, .009]), which all
other results use.

\subsection{Ablations}\label{sec:ablation}
\begin{table}[t]
\begin{minipage}[t]{0.53\linewidth}\footnotesize
\caption{\textbf{Ablations} on \dataset, seed 42; LPIPS on static surfaces. Cons., Fid.: consistency and
fidelity of revisits; 1st: fidelity before any return; s/seg: time per 2.67\,s segment with the memory read, without
decoding. Grey: controls.}
\label{tab:ablation}
\end{minipage}\hfill
\begin{minipage}[t]{0.44\linewidth}\footnotesize
\caption{\textbf{Transfer and control.} Unreal Engine: 21 walks, never seen in training. Structure: 2,931
\dataset frames with memory, measured by estimators on our frames. PROWBench: zero-shot, long track.}
\label{tab:transfer}
\end{minipage}\\[3pt]
\begin{minipage}[t]{0.53\linewidth}\vspace{0pt}\centering\footnotesize
\setlength{\tabcolsep}{2.4pt}
\begin{tabularx}{\linewidth}[t]{@{}l *{4}{>{\centering\arraybackslash}X}@{}}
\toprule
Variant & Cons.$\downarrow$ & Fid.$\downarrow$ & 1st$\downarrow$ & s/seg \\
\midrule
No memory (LTX-CWM) & .537 & .459 & .360 & \textbf{7.5} \\
No memory, 16\,s history & .585 & .507 & .365 & 13.6 \\
\midrule
Memory on every segment & .482 & .423 & \textbf{.339} & 8.4 \\
Same pixel count, random surfaces & .519 & .452 & .350 & 9.0 \\
Same pixel count, recent surfaces & .535 & .455 & .356 & 9.0 \\
Gate on the last 8\,s & .487 & .437 & .352 & 8.1 \\
\midrule
Exact depth (fine proxy) & \textbf{.468} & \textbf{.418} & -- & -- \\
Depth in $24{\times}24$ blocks & .491 & .441 & -- & -- \\
One ground plane & .486 & .435 & -- & -- \\
\midrule
\HL Ours: gate on 4\,s, coarse proxy & \HL .472 & \HL .422 & \HL .342 & \HL 8.4 \\
\midrule
\leavevmode\color{gray}Memory of another clip & \textcolor{gray}{.652} & \textcolor{gray}{.592} & \textcolor{gray}{.393} & \textcolor{gray}{8.2} \\
\leavevmode\color{gray}Memory of ground truth & \textcolor{gray}{.513} & \textcolor{gray}{.357} & \textcolor{gray}{.323} & \textcolor{gray}{8.2} \\
\leavevmode\color{gray}Memory pasted, no rendering & \textcolor{gray}{.459} & \textcolor{gray}{.458} & \textcolor{gray}{.365} & \textcolor{gray}{--} \\
\bottomrule
\end{tabularx}
\end{minipage}\hfill
\begin{minipage}[t]{0.44\linewidth}\vspace{0pt}\centering\footnotesize
\setlength{\tabcolsep}{2.4pt}
\begin{tabularx}{\linewidth}[t]{@{}l *{2}{>{\centering\arraybackslash}X}@{}}
\toprule
Measure & No mem. & Ours \\
\midrule
\multicolumn{3}{@{}l}{\textit{Unreal Engine (166 pairs)}} \\
Consistency$\downarrow$ & .633 & \textbf{.563} \\
Fidelity$\downarrow$ & .627 & \textbf{.597} \\
First visits$\downarrow$ & .543 & \textbf{.533} \\
Revisit$\uparrow$ & .47 & \textbf{.64} \\
\midrule
\multicolumn{3}{@{}l}{\textit{Structure on \dataset}} \\
Segmentation agreement$\uparrow$ & .780 & \textbf{.810} \\
Depth within 1.25$\times$$\uparrow$ & .819 & \textbf{.835} \\
\midrule
\multicolumn{3}{@{}l}{\textit{PROWBench, long track}} \\
Box IoU$\uparrow$ & \textbf{.352} & .345 \\
Reappearance IoU$\uparrow$ & \textbf{.461} & .398 \\
\bottomrule
\end{tabularx}
\end{minipage}
\end{table}

\paragraph{Memory use.} The renderer reads memory rather than ignoring it: another clip's memory is worse than none (.652), and ground-truth
memory improves fidelity (.357) while pulling the revisit away from the model's own first visit (.513;
\cref{tab:ablation}). Nor does it merely copy: pasting the memory onto the video without memory matches its consistency
(.459) but not its fidelity (.458), and the pasted videos (\cref{fig:paste-main}) jump at segment boundaries (1.55 against 1.03) and flicker along memory edges (1.78 against 1.17) on every clip. A copy scores well on a metric that rewards
copying, but looks unnatural.

\paragraph{Memory requirements.} Memory helps where the history has lapsed:
with the same number of memory pixels per frame, surfaces that have left the recent frames give .472, random ones .519
and those just seen .535; shown
everywhere, memory overwrites 80\% of the frame instead of 21\% for no further gain (.482). Geometry can be coarse: exact depth
adds little (.468), and depth in $24{\times}24$ blocks or a single ground plane keeps 71\% and 78\% of the gain. Extending the
history to 16\,s at inference (never trained) does not recover it: it costs 6.1\,s per segment, memory 0.9\,s, and is worse throughout (.585).

\subsection{Transfer and control}\label{sec:transfer}
In Unreal Engine scenes the renderer never saw in training (nine environments), memory
improves consistency on all 20 walks with returns (.071 [.058, .083]), with better fidelity and first visits
unchanged (\cref{tab:transfer}). Memory replaces proxy pixels in the reference, so it could trade structure for
appearance. On \dataset, where every moving entity is labelled, it does not by the measures we have, which run
estimators on our frames: their segmentation agrees slightly more with ground truth's with memory (+.030
[.020, .040]), their depth stays as close to the proxy, and the masks of people and
vehicles are unchanged. Memory is only as safe as the world state's labels of what can move. On PROWBench's long track, zero-shot, people other than the
protagonist fall into the static class of our vocabulary, so memory paints the remembered background over those who
walk back into view and reappearance IoU drops (.461 to .398, mostly one clip); keeping memory off people recovers
part of it (.413).

\section{Limitations and Conclusion}\label{sec:conclusion}

\paragraph{Limitations.}
Memory covers the static world as the world state labels it, and can paint over people it leaves unlabelled (\cref{sec:transfer}). Reprojection through the coarse proxy can misplace detail the renderer adds
beyond it. An error on the first visit is carried faithfully to later ones: memory makes the model consistent, and only
the renderer can make it right. What the renderer adds stays visual: the planter of \cref{fig:memory} persists in the picture, but the code does not know it exists. Long absences come from loops round four blocks in two towns,
and the stored keyframes grow by 93\,MB per minute. Nor do we train the renderer to read memory as
separate tokens, to isolate what the fixed budget is worth. A caption carrying the time since the last visit, ``returning after two hours, at dusk'', could turn a remembered sky to night.

\paragraph{Conclusion.}
A code world model already holds much of what persistent appearance needs. Reusing the proxy's geometry and the
reference the renderer already reads, without rebuilding the world, keeps what it drew. In static worlds,
forgetting is no longer a matter of time alone: what it drew two minutes ago comes back, closer than its recent view.

\bibliographystyle{plainnat}
\bibliography{references}

\clearpage
\appendix
\counterwithin*{table}{section}\counterwithin*{figure}{section}
\renewcommand{\topfraction}{0.9}\renewcommand{\bottomfraction}{0.7}\renewcommand{\textfraction}{0.08}
\renewcommand{\floatpagefraction}{0.86}\setcounter{topnumber}{3}\setcounter{bottomnumber}{2}\setcounter{totalnumber}{4}
\renewcommand{\thetable}{\thesection\arabic{table}}\renewcommand{\thefigure}{\thesection\arabic{figure}}
\section{Method details}\label{sec:appendix-impl}
\begin{center}
\fbox{\begin{minipage}{0.96\linewidth}\small
\textbf{Algorithm 1}\ \ Rendering with proxy-anchored memory\\[1pt]\rule{\linewidth}{0.4pt}\\[2pt]
\renewcommand{\arraystretch}{1.05}
\begin{tabular}{@{}p{0.66\linewidth}@{}l@{}}
\textbf{Input:} world state $W$, first frame $I_0$ &  \\
$\mathcal B\gets\{(I_0,D_0,S_0,C_0)\}$;\ history $\gets I_0$ & {\color{black!55}$\triangleright$ first keyframe} \\
\textbf{for} each segment $k$ \textbf{do} & {\color{black!55}$\triangleright$ 8 latents = 64 frames} \\
\hspace*{1.2em}$(D_t,S_t,C_t)\gets\textsc{Compile}(W,t)$ for each frame $t$ of segment $k$ & {\color{black!55}$\triangleright$ proxy and camera} \\
\hspace*{1.2em}$\mathcal V\gets$ recent keyframes and the 48 of $\mathcal B$ voted by $D_t$ & {\color{black!55}$\triangleright$ retrieval, voxel map} \\
\hspace*{1.2em}\textbf{for} each frame $t$ and pixel $\bm{u}$ \textbf{do} &  \\
\hspace*{2.4em}$\bm{X}\gets\textsc{Unproject}(\bm{u},D_t(\bm{u}),C_t)$ &  \\
\hspace*{2.4em}$\bm{m}_t(\bm{u})\gets I_j(\pi_j\bm{X})$ for the earliest adequate $j\in\mathcal V$ with & {\color{black!55}$\triangleright$ adequate: seen close enough} \\
\hspace*{3.6em}$|D_j(\pi_j\bm{X})-z_j|<\tau$ and $S_j(\pi_j\bm{X})=S_t(\bm{u})$ & {\color{black!55}$\triangleright$ same surface, same kind} \\
\hspace*{1.2em}$M_t\gets\textsc{Gate}(\bm{m}_t)$ & {\color{black!55}$\triangleright$ unseen 4\,s or seen ${<}0.7{\times}$ as far} \\
\hspace*{1.2em}\textbf{if} $M$ covers ${<}15\%$ of the segment's static pixels \textbf{then} $M\gets0$ & {\color{black!55}$\triangleright$ segment gate} \\
\hspace*{1.2em}$\mathrm{Ref}_t\gets M_t\odot\bm{m}_t+(1-M_t)\odot\mathrm{DUV}(D_t,S_t)$ & {\color{black!55}$\triangleright$ no new tokens} \\
\hspace*{1.2em}frames $I_t$ of segment $k\gets\textsc{Render}(\mathrm{Ref},\text{history},\text{caption}_k)$ & {\color{black!55}$\triangleright$ 4 steps, KV cache} \\
\hspace*{1.2em}$\mathcal B\gets\mathcal B\cup\{(I_t,D_t,S_t,C_t): t\bmod 12=0\}$, filed in the voxel map & {\color{black!55}$\triangleright$ keyframe every 0.5\,s} \\
\textbf{end for} &  \\
\end{tabular}\\[2pt]
\rule{\linewidth}{0.4pt}\\[1pt]
{\footnotesize\textbf{Notation}\\[2pt]
\setlength{\tabcolsep}{4pt}\renewcommand{\arraystretch}{1.12}
\begin{tabular}{@{}l>{\raggedright\arraybackslash}p{0.355\linewidth}@{\hspace{2.2em}}l>{\raggedright\arraybackslash}p{0.335\linewidth}@{}}
$W$, $I_0$ & world state (code), first frame & $\bm{u}$, $\bm{X}$ & a pixel and its 3D point \\
$D_t$, $S_t$ & proxy depth and classes at frame $t$ & $\pi_j\bm{X}$, $z_j$ & projection into keyframe $j$, its depth \\
$C_t$ & camera: $K$, rotation $R_t$, translation $\bm{t}_t$ & $\tau$ & depth tolerance, $0.05z_j{+}0.15$\,m \\
$\mathrm{DUV}$ & proxy encoded as the renderer's image & $\bm{m}_t$, $M_t$ & memory colours, the gate's mask \\
$\mathcal B$ & memory bank of keyframes $(I_j,D_j,S_j,C_j)$ & $\mathrm{Ref}_t$, $\odot$ & reference frame, per-pixel product \\
$\mathcal V$ & keyframes seeing the current surfaces & history & KV cache of the last 24 latents \\
\end{tabular}}
\end{minipage}}
\end{center}

\begin{figure}[!htbp]
\centering
\includegraphics[width=0.86\linewidth]{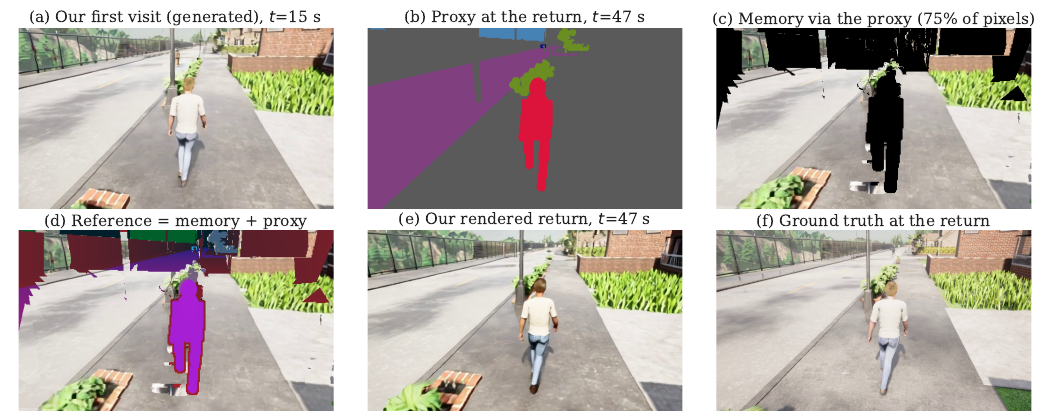}
\caption{\textbf{Reading memory at a return.} A walk passes along a sidewalk at 15\,s (a, our generated frame), walks
on and back, and returns along the same sidewalk, facing the same way, at 47\,s. The proxy (b) gives depth for every
pixel, and the memory read from the model's own earlier frames, exactly as at inference, covers 75\% of the frame (c;
black: no memory, e.g.\ sky, people and surfaces seen in the last 4\,s). Composited onto the proxy, it forms the
reference the renderer reads (d). The rendered return (e) keeps the kerb and planting it drew earlier, and also the brick
planter at bottom left, which neither the coarse proxy nor ground truth (f) has there: the renderer drew it at the first
visit, and memory keeps the model's own creation, as it would keep its mistakes.}
\label{fig:memory}
\end{figure}

\paragraph{Memory details.}
Keeping the first rendering of a place is a design choice we measured: on ten revisit pairs of the validation clips,
taking the colour from the earliest adequate keyframe gave LPIPS .218 to the first visit, against .309 when each pass
overwrote the previous one, whose memory is a copy of a copy and comes out about four times sharper than ground truth
(bidirectional renderer; its memory-training stage still used the latest view, the causal stage and inference use the
earliest). Person and animal masks are dilated before reading, because coarse silhouettes are smaller than what the renderer
draws. A keyframe
costs one $672\times384$ RGB image (0.77\,MB uncompressed); its depth, classes and camera are part of the world state.
At two keyframes per second the bank grows by about 93\,MB per minute of video, while the renderer's input stays the
same size. Measured on eight \dataset clips (38.9\,s, one A100, the selected four-step student, run back to back), a 2.67\,s
segment takes 7.4\,s without memory and 11.9\,s with it: 0.8\,s for the read on average (it tests every stored keyframe, so it grows with the take: from 0.43\,s under 20
keyframes to 1.17\,s at 60--90 on these clips, and on two 165\,s loop takes from 0.6\,s at 25 keyframes to 2.6\,s at
318, about 8\,ms and 4.6\,MB of GPU memory per keyframe) and the rest to decode the new frames into the bank. That decode is reused for the output, which leaves 6.2\,s of
final decoding instead of 38.9\,s. End to end, a frame costs 0.195\,s without memory and 0.211\,s with it (+8\%,
\cref{tab:speed}); peak memory is 57.6 against 58.9\,GiB. The \dataset takes of \cref{tab:memory} decode the whole
take once more at the end (0.25\,s per frame); the frames differ only by that second decode (2 of 255 on average), which
leaves the scores unchanged (consistency .476 and .476, fidelity .421 and .419 on these eight clips).

\begin{figure}[!htbp]
\centering
\includegraphics[width=0.5\linewidth]{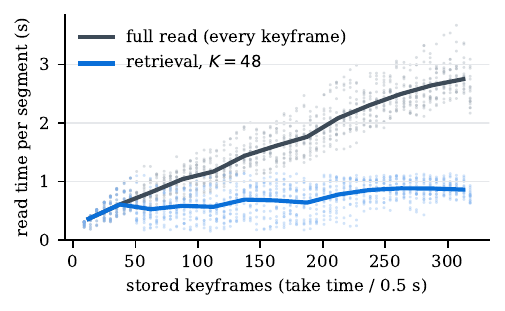}
\caption{\textbf{Read time against the size of the memory bank} on the 18 loop walks (165\,s): every segment (dots)
and the mean per 25 keyframes (lines). The full read grows by 8\,ms per stored keyframe; retrieval reads at most 48
old keyframes.}
\label{fig:retrieval}
\end{figure}

\paragraph{Retrieval.} The read needs, for each target pixel, the closest old view that saw its surface (it sets the
revisit test and the adequacy threshold) and the earliest adequate one (it gives the colour). Each keyframe's stored
proxy pixels are lifted to world points once, when it enters the bank, and filed on a 1\,m and an 8\,m grid, keeping
per cell and keyframe the closest distance from which it was seen; sky pixels are filed by viewing direction in
10\textdegree\ bins. Before a segment, its usable pixels (every second frame) are lifted the same way and looked up, on
the 1\,m grid within 24\,m of the camera and on the 8\,m grid beyond. For each cell the map predicts the closest view
and the earliest view within $\max(d, 1.25\,z_{\min})$, the read's own rule; each cell gives its pixel count as a vote
to both, sky bins to the earliest keyframe that saw them, and the exact per-pixel read runs on the $K$ most voted old
keyframes and on every recent one. Selection costs 5\,ms per segment and the map a few thousand entries per keyframe.
An exact test is not enough: on a loop take, 35--60\% of the stored keyframes see at least one pixel of a segment
(shared facades, road and sky), so dropping only those that cannot pass the depth test anywhere leaves the cost
growing with the take. \Cref{tab:retrieval} compares the read on $K$ keyframes with the full read on every segment of
the finished takes, with their own keyframes; \cref{fig:retrieval} shows the time. At $K{=}48$ the gate decides alike
on every segment and the worst loop clip keeps 98.7\% of its memory pixels. Inside the renderer, a \dataset take with
retrieval has the same gate shares on all 15 segments as the paper's take and differs from it by 0.46 of 255 on average;
with the full read, the modified pipeline (only keyframes on the GPU) reproduces the paper's take bit for bit. Rendered
end to end with retrieval, the 18 loop walks (62 segments each, so any error could compound) score consistency .524
against .521 with the full read (paired difference .003 [$-$.002, .009]; .502 against .497 at absences of 90\,s or more),
fidelity .563 against .561 (.002 [$-$.002, .005]) and Revisit .62 against .63; the memory read takes 0.96\,s per
segment past 250 keyframes, selection included, and peak GPU memory is 60.2\,GiB.

\begin{table}[!htbp]
\centering\small
\caption{\textbf{Retrieval against the full read}, on the segments where the gate opens: share of the full read's memory
pixels the retrieval also fills, share filled from the same keyframe, and mean colour difference (of 255) where both
fill. Read time per segment: mean over all segments; at $\geq$250 stored keyframes for the loop walks (over two
minutes). Segments: every 64-frame segment from the first with keyframes older than 4\,s, less one warm-up per take
(59 per loop walk, 12 per clip). One A100.}
\label{tab:retrieval}
\setlength{\tabcolsep}{4pt}
\begin{tabular*}{\linewidth}{@{\extracolsep{\fill}}l cccc cccc@{}}
\toprule
& \multicolumn{4}{c}{Loop walks (18 clips, 1{,}062 segments)} & \multicolumn{4}{c}{\dataset (48 clips, 576 segments)} \\
\cmidrule(lr){2-5}\cmidrule(lr){6-9}
Keyframes read & filled & same source & colour & time (late) & filled & same source & colour & time \\
\midrule
all (full read) & 100\% & 100\% & 0 & 1.64 (2.63)\,s & 100\% & 100\% & 0 & 0.68\,s \\
$K{=}24$ & 97.4\% & 95.3\% & 0.63 & \textbf{0.52} (\textbf{0.58})\,s & 99.30\% & 96.44\% & 0.45 & \textbf{0.51}\,s \\
$K{=}32$ & 98.7\% & 97.3\% & 0.43 & 0.59 (0.69)\,s & 99.67\% & 98.56\% & 0.17 & 0.56\,s \\
\HL $K{=}48$ (default) & \HL 99.6\% & \HL 98.8\% & \HL 0.22 & \HL 0.70 (0.88)\,s & \HL 99.95\% & \HL 99.83\% & \HL 0.02 & \HL 0.62\,s \\
$K{=}64$ & \textbf{99.8\%} & \textbf{99.4\%} & \textbf{0.12} & 0.76 (1.01)\,s & \textbf{100.00\%} & \textbf{100.00\%} & \textbf{0.00} & 0.67\,s \\
\bottomrule
\end{tabular*}
\end{table}

\section{Training and implementation}\label{sec:appendix-train}
\begin{table}[!htbp]
\centering\small
\caption{Training and inference settings. All runs use A100-80GB GPUs.}
\label{tab:impl}
\begin{tabular}{l p{10.6cm}}
\toprule
\multicolumn{2}{l}{\textit{Bidirectional proxy renderer (\cref{sec:bidir}), three LoRA stages}}\\
Backbone & LTX-2.3 (22B), $672\times384$, 24\,fps, 121-frame windows; proxy (DUV) as in-context reference \\
Stage 1 & LoRA rank 128, lr $5\times10^{-5}$ cosine, 2{,}250 steps; first frame $p{=}0.9$; 4-latent clean prefix $p{=}0.3$ \\
Stage 2 & from stage 1, 1{,}500 steps, lr $3\times10^{-5}$; prefix $p{=}0.5$, of which 75\% noised to
$\sigma\sim\mathcal U(0,0.5)$ with timestep $\sigma$ \\
Stage 3 (memory) & from stage 2, 750 steps, lr $5\times10^{-5}$, batch 32: a memory sample for every window after the
first, half ``all surfaces seen 2–15\,s ago'', half revisit-gated; half with blurred sources ($\sigma\in\{0.6,1.2\}$\,px);
coverage $\geq3\%$; memory sentence before the caption \\
\midrule
\multicolumn{2}{l}{\textit{Causal renderer (\cref{sec:causal})}}\\
Initialization & LTX-2.3 with the stage-3 LoRA fused in; full fine-tune, 19.0B trainable parameters \\
Window & 2–4 segments (4 at 95\%) of one grid; grid 0 = 8-latent segments, three grids of random 6–9 latents \\
History & copies noised to $h\sim\mathcal U(0.1,0.3)$ and labelled; block-causal mask \\
Reference & proxy (0.5), revisit memory (0.25), all-surfaces memory (0.25); no memory sentence \\
Optimization & AdamW $8.5\times10^{-6}$, weight decay 0.01, warm-up 200, cosine to $0.1\times$, clip 1, EMA 0.999,
text dropout 0.2; 32 GPUs, 32 windows per step, 2{,}000 steps \\
\midrule
\multicolumn{2}{l}{\textit{Distillation (\cref{sec:dmd})}}\\
Models & student, critic and frozen teacher, all full models initialized from the causal teacher \\
Rollout & $K\sim\mathcal U\{1..12\}$ segments, first $r\sim\mathcal U\{0..K{-}1\}$ ground truth; memory painted from the
rollout's own frames; exit step uniform over the 4-step ladder \\
Losses & decoupled DMD with CFG augmentation (scale 3); critic flow matching every iteration; discriminator on 5 teacher
depths \\
Optimization & AdamW ($\beta_1{=}0$), $10^{-5}$ (student, critic), $2\times10^{-5}$ (discriminator); student EMA 0.99 from
iteration 50; 32 GPUs; stopped and selected: EMA at iteration 600 \\
\midrule
\multicolumn{2}{l}{\textit{Inference}}\\
Causal & segments of 8 latents (2.67\,s); history 24 latents noised to 0.2; key--value cache \\
Teacher & 30 Euler steps, CFG 3, spatio-temporal guidance 1, guidance rescale 0.7 \\
Student & 4 steps, ladder $\{1, 0.909, 0.725, 0.422, 0\}$, fresh noise between steps, no guidance \\
Memory & keyframe every 0.5\,s; revisit gate: recent 4\,s, closer factor 0.7, coverage $\geq15\%$; colour from the earliest
adequate view ($\leq1.25\times$ the closest distance); depth tolerance $0.05z+0.15$\,m; retrieval: 48 voted keyframes \\
\bottomrule
\end{tabular}
\end{table}

\begin{table}[!htbp]
\centering\small
\caption{Compute of the stages that produced the final renderer (wall-clock $\times$ GPUs, from the job records).}
\label{tab:gpuh}
\begin{tabular}{l c c c}
\toprule
Stage & GPUs & wall-clock & GPU-hours \\
\midrule
Bidirectional stage 1 & 4 & 9.7\,h & 39 \\
Bidirectional stage 2 (noisy prefix) & 4 & 5.9\,h & 23 \\
Bidirectional stage 3 (memory) & 16 & 3.4\,h & 54 \\
Causal full fine-tune (2{,}000 steps) & 32 & 30.3\,h & 970 \\
Distillation (to iteration 600, two job segments) & 32 & 36.9\,h & 1{,}180 \\
\midrule
Total & & & $\approx$2{,}270 \\
\bottomrule
\end{tabular}
\end{table}

\paragraph{Backbone and resolution.}
We render at $672\times384$, so a latent frame is a $21\times12$ grid of tokens. This is also the proxy resolution of
CWM; halving it would shrink the protagonist to about a single token. CWM's MiniMax-H3 renderer reads its proxy through
the same kind of in-context reference, but its LoRA does not transfer to another backbone, so we train our own. The
text encoder is LTX's own Gemma, on whose features the transformer was pretrained. Streaming CWM renders at
$1344\times768$; all models are scored at $672\times384$.

\paragraph{Causal training windows.}
A window holds $N$ consecutive segments, four in 95\% of windows and otherwise two or three, laid out as
$[\,\text{reference}\mid \text{segment}_1 \mid \text{copy}_1 \mid \dots \mid \text{segment}_N\,]$. The segments of a
window draw independent noise levels from a shifted logit-normal. Windows are cut from four segment grids: one matches
inference (8-latent segments), and three use random lengths of 6–9 latents, so the model cannot learn where boundaries
fall. Text cross-attention is masked so that every block reads only its own segment's caption. Besides the attention
weights, full fine-tuning also adapts the timestep embedder and the adaptive normalization, which LoRA variants left
frozen.

\paragraph{Memory sentence.} When the bidirectional renderer first learns to read memory, its caption begins with
one sentence that announces the new kind of reference: \emph{``Memory: parts of the reference show, in real colours,
places already seen earlier in this take. Keep those surfaces exactly as shown.''} The causal renderer and the student
are trained and run without it.

\paragraph{Distillation details.}
The first $r\sim\mathcal U\{0,\dots,K-1\}$ of the $K$ rollout segments are ground truth (hybrid forcing). The last
segment stops at a random step of the ladder, and its prediction is the sample. The generator follows the
distribution-matching gradient (critic minus teacher) with classifier-free-guidance augmentation at scale 3; the critic
is trained by flow matching on the student's samples at every iteration; a light discriminator on the teacher's hidden
states at five depths adds an adversarial term.

\subsection{Training data and captions}\label{sec:appendix-data}
\paragraph{Paired CARLA renders.}
CWM's GTA training pairs are not released. We re-render Streaming CWM's training clips (same manifest and seeds,
without Town04) with its open pipeline~\citep{liao2026streamingcwm} in CARLA~\citep{dosovitskiy2017carla}. Each clip
follows a walker along a sidewalk, out, back and out again, with a third-person camera, traffic, one of seven weather
presets and one of four towns (Town01/03/05/10HD), for 38.9\,s at 24\,fps. Each clip comes with the RGB target; the
fine proxy, CARLA's own depth and segmentation; and a coarse proxy rebuilt from the scene's boxes, lanes and walker
skeleton with the primitives of open-code-world-model, which is what a coding agent would produce. We train on the
coarse proxy only. Quality control rejects clips where the protagonist is hidden or buried, the camera is pressed into
geometry, or the route is not completed; 357 of 368 clips pass, 3.9\,h in total.

\paragraph{Captions for training.}
Window captions (5\,s windows) are written by Qwen3-VL-32B in a short format: the protagonist's appearance, written once
per clip from the frame where the protagonist is largest; the scene and camera in at most 70 words, with the simulator's
true weather; a timeline of the protagonist's movement taken from the simulator; and the other visible actors. CWM's
long captions exceed the 1{,}024-token text window of LTX (3 of 10 were truncated in a test) and spend most of their
length on limb motion that the proxy already fixes; ours average about 340 Gemma tokens. Segment captions are cut from
the windows: 22{,}229 segments over 361 clips, the 357 training clips and the four validation clips.

\paragraph{Captions for testing.}
At test time no caption describes the scene beyond the first five seconds. Every segment caption keeps the appearance
and scene paragraphs of the first window (written by the VLM from eight ground-truth frames of its 5\,s, the
protagonist's appearance from the frame in the first 2\,s where they are largest), adds the protagonist's action
timeline of that segment from the simulator, and drops the other actors, which the VLM described from ground-truth
frames. Baselines receive a caption of frame 0 in their own format.

\FloatBarrier
\section{Evaluation data and metrics}\label{sec:appendix-bench}
\paragraph{Return pairs in detail.}
Pairs are computed from ground-truth geometry and committed before any model is run. Every 0.5\,s, an anchor frame $i$
samples 600 points of its static surface (no sky, people, animals, vehicles, nothing beyond 80\,m), and projects them
into every later frame with ground-truth depth, cameras and an occlusion test. A \emph{return} is a run of frames that
sees at least 30\% of the surface after at least 5\,s in which less than 5\% of it was visible (the absence); its frame
$j$ is the one whose camera is closest to the anchor's. Pairs are split by absence (5--10, 10--20, $\geq$20\,s) and by
type: start-pose returns (anchor in the first 2\,s), where the first frame alone can help, and mid-path returns, where
it cannot. Pairs within 2\,m and 20\textdegree\ are close-pose. Each pair gets up to three control pairs with the
same time gap and no co-visibility. \dataset yields 365 pairs on 48 clips (212 at 5--10\,s, 152 at 10--20\,s, one beyond
20\,s; 332 mid-path; 99 close-pose). Out-and-back walks rarely give longer absences, because the return leg keeps part
of a region in view (\cref{sec:appendix-absence}). Since our renderer's history spans 8\,s, we also split returns at
that horizon: 189 of the 365 pairs (and 251 of the 378 on \dataset-long) come back after the surface left the explicit
history window. Counts differ slightly by analysis: \cref{tab:memory} and every comparison across models use the 358
pairs with valid pixels in the region every model covers; the gate audit (\cref{sec:appendix-ablation}) keeps the 361
with at least 300 such pixels in its own warp; comparisons of our renderer with its own variants on the full frame use
all 365.

\paragraph{Clip selection.}
In \dataset, four Town03 clips fell back to a navigation-mesh route, which training never uses; by a rule fixed before
rendering, they were replaced with the next passing Town03 seeds on a sidewalk route. For \dataset-long we rendered 48
seeds (from 310000) and kept all 30 that pass quality control on a sidewalk route (Town01 11, Town03 7, Town10HD 12);
Town05 yielded one and is left out.

\paragraph{Scoring horizon.}
Out-and-back walks end where they began, so returns cluster at the end of a clip: on \dataset, 43 of the 365 pairs
have their return in the last five frames, and stopping at 37.3\,s, where whole 8-latent segments end, would keep only
243 pairs and 71 of the 152 pairs with 10--20\,s absences. Every model therefore renders all 934 frames. Samplers that
emit whole chunks run past the last frame on a padded view of the clip, in which the last camera and proxy frame are held
(ours: 15 segments, 961 frames; Matrix-Game~3.5: 8 blocks; Memorizon: 39\,s; \scwm pads its last chunk itself), and
frames after the clip are discarded. Outputs of other resolutions are resized to $672\times384$ and scored on the image
region every model covers (rows and columns); masks are dilated by 2\,px; LPIPS uses AlexNet, with its spatial map
averaged over the mask. Bootstrap intervals use 2{,}000 resamples of the clips. Gain depends on the control pairs, so it
is compared only within one table. Seeds: ours and LTX-CWM on \dataset average three seeds (42, 43, 44;
standard deviation $\leq$.004 LPIPS); every other run, ablations and baselines included, uses one seed.

\paragraph{Metric sanity checks.}\label{sec:appendix-sanity}
On one validation clip (9001), we scored degenerate outputs alongside two models.
\begin{table}[!htbp]
\centering\small
\caption{Sanity checks of the revisit metrics (clip 9001). Consistency LPIPS on all and on close-pose pairs.}
\label{tab:sanity}
\begin{tabular}{l c c c c}
\toprule
Row & Consistency (all)$\downarrow$ & Consistency (close)$\downarrow$ & Revisit$\uparrow$ & Gain$\uparrow$ \\
\midrule
Ground truth (reference) & .214 & .153 & .71 & .71 \\
\model (4 steps) & .367 & .299 & .54 & .50 \\
\scwm & .633 & .599 & .38 & .36 \\
First frame repeated & .541 & -- & 1.00 & 0.00 \\
Shuffled frames & .614 & -- & -- & -- \\
\bottomrule
\end{tabular}
\end{table}
A frozen first frame gets a perfect Revisit and zero Gain, so Gain removes what is shared regardless of the place.
Shuffled frames score far below our renderer (.614 vs.\ .367), and \scwm is at the level of shuffled frames (.633). The
ground-truth reference reflects lighting, motion and the limits of the warp, not a change in the scene.

\subsection{Actual surface absence}\label{sec:appendix-absence}
\begin{figure}[!htbp]
\centering
\includegraphics[width=\linewidth]{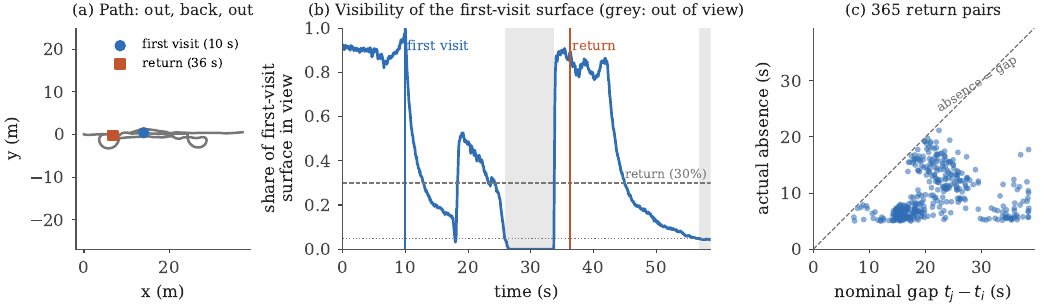}
\caption{\textbf{Nominal gap versus actual absence.} (a) An out-and-back walk (60\,s pilot clip). (b) The share of the
surface seen at 10\,s that is in view at each later time: it leaves the view for 8\,s (grey) before the return at
36\,s, 26\,s after the first visit. (c) All 365 return pairs of \dataset: almost all lie far below the diagonal.}
\label{fig:absence}
\end{figure}

Let $\mathcal S_i$ be the static surface points seen in frame $i$ (600 samples, no sky, people, animals or vehicles,
within 80\,m), and $\mathcal V_t$ the points visible in frame $t$ (in view and passing the depth test of the memory).
The visibility of frame $i$'s surface at time $t$ is
\begin{equation}
  v_i(t)=\frac{|\mathcal S_i\cap\mathcal V_t|}{|\mathcal S_i|}.
\end{equation}
A return $j$ of $i$ sees $v_i(t_j)\geq0.3$ after an interval in which $v_i(t)<0.05$; the nominal gap is
$T_\mathrm{gap}=t_j-t_i$, and the actual absence is the longest such interval,
\begin{equation}
  T_\mathrm{absence}=\max\{\,b-a \;:\; [a,b]\subseteq[t_i,t_j],\ v_i(t)<0.05\ \forall t\in[a,b]\,\}.
\end{equation}
We propose that revisit difficulty be reported by $T_\mathrm{absence}$, the time a surface was actually unobserved,
rather than by $T_\mathrm{gap}$. On out-and-back walks the two differ by a factor of two or more, because the walk back
keeps part of a region in view (\cref{fig:absence}).

\begin{table}[!htbp]
\centering\small
\caption{Nominal gap and actual absence of the frozen return pairs (protocol of \cref{sec:benchmark}).}
\label{tab:absence}
\setlength{\tabcolsep}{3.5pt}\footnotesize
\begin{tabular}{@{}l c c c c c c@{}}
\toprule
Set & clips & pairs & median gap & median absence & longest absence / clip & gap / absence $\geq$20\,s \\
\midrule
Validation (9000--9003) & 4 & 44 & 22.0\,s & 7.6\,s & 8.5--17.9\,s & 24 / 0 \\
Pilot (60\,s) & 2 & 19 & 33.9\,s & 9.1\,s & 15.0--17.1\,s & 19 / 0 \\
\dataset & 48 & 365 & 20.9\,s & 8.3\,s & 6.7--21.2\,s & 199 / 1 \\
\dataset-long & 30 & 378 & 32.6\,s & 9.7\,s & 14.5--20.9\,s & 337 / 2 \\
\bottomrule
\end{tabular}
\end{table}

Lengthening the clip does not lengthen the absence: on the one-minute \dataset-long, the median gap grows from 20.9 to
32.6\,s, but the median absence only from 8.3 to 9.7\,s, and the longest absence per clip stays at 15--21\,s. Long-horizon generation therefore does not by itself test long-horizon memory; absences of 20\,s
and more need routes that leave a region for good, such as loops.

\section{Baselines and computational cost}\label{sec:appendix-baselines}
Each baseline's setting was chosen on CARLA validation clips 9000, 9001 and 9003 (20\,s, one seed), among at most four
settings per model, and then fixed for every test clip. A setting was adopted when it scored better on LPIPS and
CIEDE2000 on the validation clips, with side-by-side sheets as a check; when settings were close, we kept the one
nearest to the authors' own inference setup. Obvious input errors (for example a caption that calls a third-person clip
first-person) are corrected by hand and listed here.
\begin{table}[!htbp]
\centering\small
\caption{Chosen baseline settings (fixed after validation); their cost is in \cref{tab:speed}. Native output resolution:
$1344{\times}768$ (\scwm, Invoker-Render), $864{\times}480$ (Matrix-Game 4.0), $1280{\times}704$ (Memorizon, Matrix-Game 3.5),
$672{\times}384$ (ours); every model is scored at $672{\times}384$.}
\label{tab:settings}
\begin{tabular}{l p{11cm}}
\toprule
Model & Setting \\
\midrule
\scwm & coarse proxy; its own static caption of frame 0; official 4-step sampler; 55 chunks (934 frames) \\
Memorizon & released $1280\times704$ 4-step model, no CFG; 1 unit $=4$\,m; its own captioner on frame 0; retrieval $k=6$ \\
Matrix-Game 4.0 & racing checkpoint; racing-style prompt of frame 0 (Qwen3-VL-8B); our coarse proxy in its low-poly style
(void as geometry); quality preset; sink = frame 0 \\
Matrix-Game 3.5 & our cameras as metric poses; our caption of frame 0; released distilled first-person model; 8 blocks \\
Invoker-Render & released causal transformer with the public StreamRender-H3 causal decoder (the release ships no
decoder; we assume this one) and a reconstructed system prompt; our coarse proxy in its depth-and-class-colour encoding
at $448\times256$; our caption, written as for the other models; production preset; 940 frames at $1344\times768$ \\
\bottomrule
\end{tabular}
\end{table}

\begin{table}[!htbp]
\centering\small
\caption{\textbf{Cost} on A100-80GB GPUs at native resolution and frame rate (\cref{sec:appendix-baselines}); GPU-s/s $=$ GPUs $\times$ s/frame $\times$ fps; medians over clips,
decoding included. GPU-s/s: GPU-seconds per second of video. Mem.: tokens added to carry memory.}
\label{tab:speed}
\setlength{\tabcolsep}{4pt}
\begin{tabular}{@{}l c c c c c c@{}}
\toprule
Model & GPUs & fps & s/frame & GPU-s/s$\downarrow$ & GiB & Mem. \\
\midrule
\scwm & 2 & 24 & 0.73 & 35.0 & 61.7 & 0 \\
Invoker-Render & 8 & 24 & 0.20 & 39.1 & 78.9 & 0 \\
Matrix-Game 4.0 & 1 & 24 & \textbf{0.11} & \textbf{2.7} & \textbf{20.1} & 0 \\
\leavevmode\color{gray}Memorizon & \color{gray}1 & \color{gray}16 & \color{gray}0.39 & \color{gray}6.3 & \color{gray}31.3 & \color{gray}6 lat. \\
\leavevmode\color{gray}Matrix-Game 3.5 & \color{gray}1 & \color{gray}16 & \color{gray}1.44 & \color{gray}23.1 & \color{gray}63.8 & \color{gray}patches \\
LTX-CWM & 1 & 24 & 0.195 & 4.7 & 57.6 & -- \\
\HL\model & \HL 1 & \HL 24 & \HL 0.211 & \HL 5.1 & \HL 58.9 & \HL 0 \\
\bottomrule
\end{tabular}
\end{table}

\section{Extended memory evaluation}\label{sec:appendix-results}
\begin{figure}[!htbp]
\centering
\includegraphics[width=\linewidth]{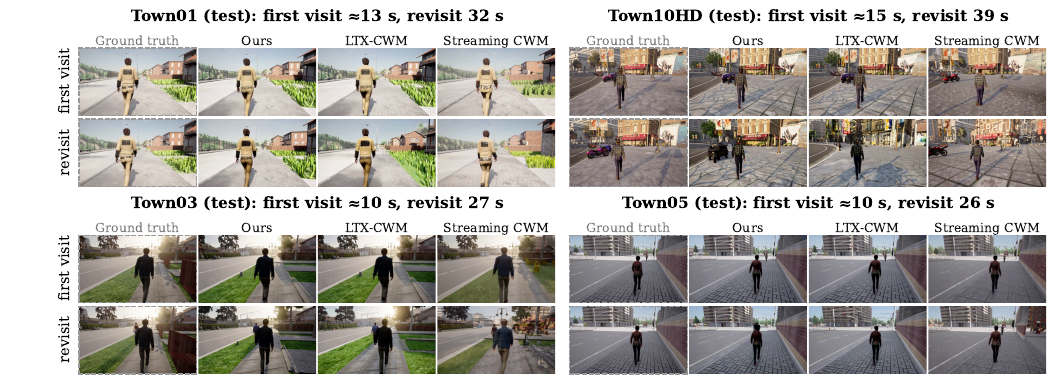}
\caption{\textbf{Revisits on held-out \dataset clips}, one per town, chosen from geometry alone (the close-pose,
mid-path return with the longest absence), before looking at any output. Each column's first visit is taken within 2\,s to match its revisit view.}
\label{fig:gallery-test}
\end{figure}

\Cref{fig:gallery-test} shows a revisit on a held-out clip of each town, chosen from geometry alone.

\paragraph{Fidelity over the whole take.} \Cref{tab:fid-time} scores every frame (every sixth, on static surfaces of
the region all models cover) against ground truth, not only the returns. Memory leaves the first 10\,s unchanged, where
there is little to remember, and lowers the error from then on; the 30-step teacher drifts in colour ($\Delta E$ 5.1).

\begin{table}[!htbp]
\centering\small
\caption{\textbf{Fidelity over the whole take} on \dataset (48 clips, 38.9\,s). Static LPIPS and PSNR against ground
truth on every sixth frame, per 10\,s of the take; $\Delta E$: distance between mean Lab colours of the frame and of
ground truth. Means over clips. Grey rows receive the camera instead of the proxy.}
\label{tab:fid-time}
\setlength{\tabcolsep}{4.5pt}
\begin{tabular}{l cccc c c c}
\toprule
& \multicolumn{4}{c}{Static LPIPS$\downarrow$ by time} & & & \\
\cmidrule(lr){2-5}
Model & 0--10\,s & 10--20\,s & 20--30\,s & 30--39\,s & LPIPS$\downarrow$ & PSNR$\uparrow$ & $\Delta E\downarrow$ \\
\midrule
\scwm & .359 & .481 & .460 & .509 & .451 & 16.16 & 4.2 \\
Invoker-Render & .363 & .534 & .483 & .537 & .478 & 15.19 & 4.5 \\
Matrix-Game 4.0 & .541 & .657 & .661 & .675 & .632 & 10.47 & 21.3 \\
\color{gray}Memorizon & \color{gray}.557 & \color{gray}.693 & \color{gray}.670 & \color{gray}.690 & \color{gray}.652 & \color{gray}12.39 & \color{gray}10.1 \\
\color{gray}Matrix-Game 3.5 & \color{gray}.552 & \color{gray}.669 & \color{gray}.635 & \color{gray}.675 & \color{gray}.632 & \color{gray}13.24 & \color{gray}10.1 \\
\midrule
\HL\model (4 steps) & \HL .287 & \HL\textbf{.395} & \HL\textbf{.358} & \HL\textbf{.434} & \HL\textbf{.367} & \HL 17.39 & \HL\textbf{2.9} \\
\model teacher (30 steps) & \textbf{.284} & .400 & .369 & .454 & .375 & \textbf{17.46} & 5.1 \\
LTX-CWM (no memory) & .287 & .418 & .401 & .463 & .390 & 16.84 & 3.5 \\
\bottomrule
\end{tabular}
\end{table}

\paragraph{Paired comparison with LTX-CWM.} On the same pairs and three seeds each (42, 43, 44), memory lowers
consistency LPIPS by .067 (95\% bootstrap interval over clips [.051, .086]) and improves it on 46 of 48 clips; by .086
[.064, .108] within the 8\,s history (48 of 48 clips) and by .050 [.034, .068] beyond it (36 of the 40 clips with such
returns). Seeds move the clip averages by at most .004.

\paragraph{One-minute takes.} On \dataset-long every model renders the whole one-minute clip and is scored on the same 378 frozen pairs (\cref{tab:long}).

\begin{table}[!htbp]
\centering\small
\caption{\textbf{One-minute takes}, \dataset-long: 30 clips, 378 pairs, every model on the whole clip; LPIPS on static surfaces, Revisit and Gain on close-pose pairs. Grey: camera input.}
\label{tab:long}
\begin{tabularx}{0.75\linewidth}{@{}l *{4}{>{\centering\arraybackslash}X}@{}}
\toprule
Model & Fid.$\downarrow$ & Cons.$\downarrow$ & Revisit$\uparrow$ & Gain$\uparrow$ \\
\midrule
\scwm & .546 & .565 & .49 & .37 \\
Invoker-Render & .551 & .522 & .58 & .46 \\
Matrix-Game 4.0 & .675 & .612 & .33 & .25 \\
\leavevmode\color{gray}Memorizon & \textcolor{gray}{.693} & \textcolor{gray}{.600} & \textcolor{gray}{.57} & \textcolor{gray}{.26} \\
\leavevmode\color{gray}Matrix-Game 3.5 & \textcolor{gray}{.672} & \textcolor{gray}{.619} & \textcolor{gray}{.39} & \textcolor{gray}{.33} \\
LTX-CWM & .515 & .534 & .59 & .52 \\
\HL\model & \HL\textbf{.465} & \HL\textbf{.405} & \HL\textbf{.78} & \HL\textbf{.68} \\
\midrule
Ground truth & -- & .263 & .86 & .78 \\
\bottomrule
\end{tabularx}
\end{table}

\paragraph{Gain by history coverage.} Memory gains less beyond the 8\,s history than within it, and the difference goes with
where those returns are rather than with their age. Returns beyond 8\,s come back from farther (16.7 against 9.3\,m on average), with less of the frame covered by
memory (26 against 37\%), and are rarely close-pose (7 against 48\%). On close-pose returns, memory closes 54\% of the
gap to ground truth beyond 8\,s and 52\% within it, and over all pairs the gain (LPIPS without memory minus with it)
correlates with memory coverage ($r=.58$) and against distance ($r=-.54$) more than with absence ($r=-.28$) (seed 42,
full frame). A linear regression of the per-pair gain (LPIPS
without memory minus with it) on standardized coverage, distance, absence and view angle, with intervals from resampling
clips, gives coverage $+.030$ [.019, .040], distance $-.025$ [$-.037$, $-.012$], absence $+.003$ [$-.006$, .011] and
view angle $+.004$ [$-.011$, .015] ($R^2=.38$, 358 pairs, 48 clips): after accounting for coverage, distance and view
angle, absence shows no statistically clear association with the gain within the range of our returns (up to about
20\,s). This is an association, not a controlled test of age.

\paragraph{Per-point memory age.} A pair's absence is the longest time its surface was out of view, so a revisit
may still show points seen shortly before. \Cref{tab:age} instead gives each compared pixel the time since its surface
point was last seen (ground-truth geometry, sampled every 0.5\,s) and averages consistency per age. Most compared pixels
were seen less than 4\,s earlier (90\%), but 197 pairs have enough pixels last seen 16\,s or more before; there, memory
lowers consistency from .600 to .550, as much as at 8--16\,s. Consistency is the spatial LPIPS map averaged over the
pixels of each age group; its features see a neighbourhood, so a pixel's score also reflects nearby pixels of other
ages.

\begin{table}[!htbp]
\centering\small
\caption{\textbf{Consistency by memory age} on \dataset (LPIPS, lower is better): pixels grouped by the time since
their surface point was last seen; pairs with at least 500 such pixels.}
\label{tab:age}
\begin{tabular}{l cccc}
\toprule
Time since last seen & 0--4\,s & 4--8\,s & 8--16\,s & $\geq$16\,s \\
\midrule
Pairs / clips & 272 / 48 & 167 / 46 & 161 / 42 & 197 / 40 \\
Pixels (millions) & 28.9 & 1.43 & 0.75 & 1.06 \\
\midrule
\scwm & .538 & .535 & .605 & .640 \\
LTX-CWM (no memory) & .499 & .513 & .554 & .600 \\
\HL\model & \HL\textbf{.428} & \HL\textbf{.471} & \HL\textbf{.501} & \HL\textbf{.550} \\
Ground truth & .303 & .386 & .366 & .382 \\
\midrule
Gain from memory & .072 & .042 & .053 & .049 \\
95\% interval & [.056, .089] & [.029, .056] & [.029, .084] & [.030, .071] \\
\bottomrule
\end{tabular}
\end{table}

\subsection{Loop walks: absences of one to two minutes}\label{sec:appendix-loop}
Out-and-back walks keep a region partly in view, so their absences stay under 21\,s. For long absences we render walks
that go once round a block on its sidewalks and pass the start again in the same direction (165\,s, 3,960 frames),
with the same renderer, sensors and coarse-proxy compiler. Blocks are found from the map; the protagonist is moved
along the planned path directly rather than by CARLA's walker controller, which cut across the road at corners, and
corner planters, trees and posts on the path are removed. The selection rule (the first ten clips per town that pass
quality control, in seed order) was fixed before any model ran and gives 18 clips: ten in Town10HD on three blocks
(114, 164 and 169\,m) and eight in Town01 on one (188\,m). Return pairs come from the same finder as \dataset: 978
pairs, absences from 5 to 129\,s, median 82\,s (307 at 30--60\,s, 264 at 60--90\,s, 383 at $\geq$90\,s). We run our
renderer and LTX-CWM (seed 42); baselines are not run on this set. Scores use the full frame.

\begin{table}[!htbp]
\centering\small
\caption{\textbf{Loop walks} (18 clips, 978 return pairs, median absence 82\,s). Consistency by absence; intervals
over clips.}
\label{tab:loop}
\setlength{\tabcolsep}{4pt}\footnotesize
\begin{tabular}{@{}l cccc cc@{}}
\toprule
& \multicolumn{4}{c}{Consistency LPIPS$\downarrow$} & & \\
\cmidrule(lr){2-5}
Model & all & 30--60\,s & 60--90\,s & $\geq$90\,s & Fidelity$\downarrow$ & Revisit$\uparrow$ \\
\midrule
LTX-CWM (no memory) & .634 & .634 & .651 & .617 & .650 & .37 \\
\HL\model & \HL\textbf{.521} & \HL\textbf{.512} & \HL\textbf{.566} & \HL\textbf{.497} & \HL\textbf{.561} & \HL\textbf{.63} \\
\midrule
Difference & $-$.113 & $-$.122 & $-$.085 & $-$.121 & $-$.089 & +.25 \\
95\% interval & [$-$.137, $-$.094] & [$-$.192, $-$.082] & [$-$.125, $-$.047] & [$-$.140, $-$.103] & [$-$.113, $-$.066] & [.21, .30] \\
Clips & 18 & 4 & 13 & 14 & 18 & 18 \\
\midrule
Ground truth & .298 & & & & -- & .92 \\
\bottomrule
\end{tabular}
\end{table}

Memory improves consistency on all 18 clips. The absence bins follow the blocks (30--60\,s is the 114\,m block,
$\geq$90\,s mostly Town01), so they mix time and scene; within each block memory still gains .075 to .122. The two
renderers generate the same latents until the first return, since memory only appears there, so the comparison isolates
memory. Over the whole take, fidelity is equal for the first 80\,s and then stays at .55--.59 with memory while it
climbs to .61--.65 without it.

\paragraph{Age of recalled memory.} A pair's absence is the longest time its surface was out of view. On
these walks the start comes back into view from afar while the protagonist walks towards it, so at the return 95\% of
the scored pixels were last seen less than 4\,s earlier (the point age of \cref{sec:appendix-results}), but only from
much farther away. What memory supplies is the close view: recomputing, from geometry, the memory each return reads,
memory covers 75\% of the scored pixels (836 of 978 pairs), and the keyframes it reads them from are 119\,s old on
median (10\% quantile 81\,s; fewer than 0.1\% under 60\,s). On those pixels memory lowers consistency from .638 to
.509 (.128 [.109, .152], 18 clips); on the scored pixels without memory, which the history still shows, by .098.

\FloatBarrier
\section{Extended ablations}\label{sec:appendix-ablation}
\begin{figure}[!htbp]
\centering
\includegraphics[width=\linewidth]{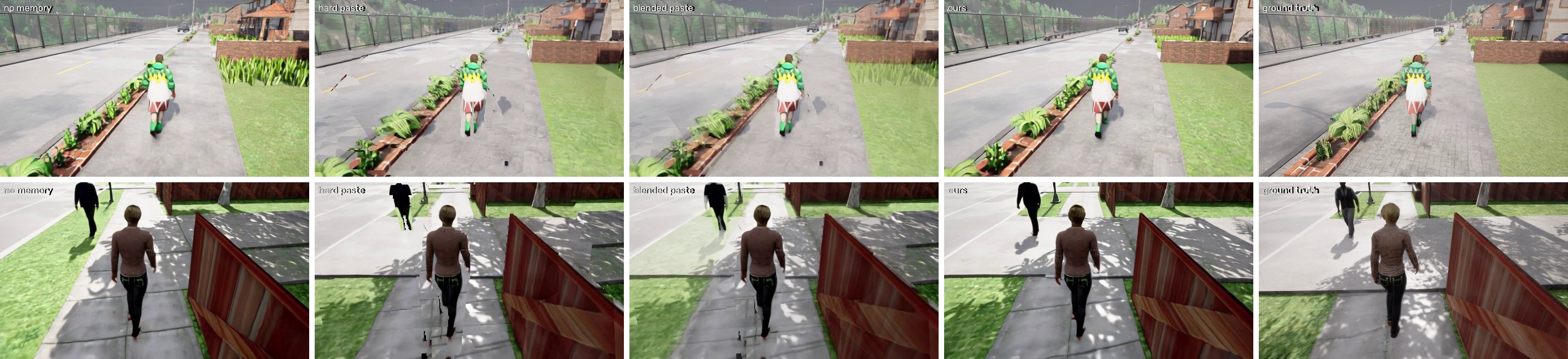}
\caption{\textbf{Pasting memory versus rendering it}, two test revisits. From left: no memory, memory pasted, pasted
and blended, \model, ground truth. Pasting tears surfaces, copies parts of the protagonist from old keyframes and cuts
through a passer-by; with the same memory, the renderer gives a clean frame.}
\label{fig:paste}
\end{figure}

\paragraph{Pasted memory.} We paste the memory our method would read onto the LTX-CWM video,
with the same masks, keyframes taken from the pasted video itself (one read per segment, the same gate), either
directly or blended (mask blurred by 4\,px, weight 0.75). Against our renderer on the same 365 pairs, the hard paste
is .013 lower in consistency ([$-$.028, .002], not significant), the blend .004; but fidelity is .037 [.028, .047] and
.029 [.021, .038] worse, Revisit and Gain are lower (.69 against .72; .57 against .61), and both are worse on all 48
clips in jumps at segment boundaries (1.55 and 1.43 against 1.03, relative to ordinary consecutive frames) and in
flicker along memory edges (1.78 and 1.45 against 1.17; no memory 1.16). A segment jump is the mean Lab difference (at
$168\times96$) between the last frame of a segment and the first of the next, divided by the median difference of the
eight consecutive frame pairs on each side, so 1 means no jump. Edge flicker is the mean change of $L$ between
consecutive frames on a 3-pixel band around the memory mask, divided by the same change on pixels at least 8 pixels
from the band, which normalises for the frame's overall change under camera motion, though not exactly. Both are averaged over a clip's segments or memory frames, then over clips. Consistency alone cannot separate rendering
from copying; the renderer adds fidelity and integrates memory without visible edges (\cref{fig:paste}).

\paragraph{Untrained readers.} We composite the same revisit memory into the reference of the
stage-2 bidirectional renderer (\cref{tab:impl}), which has never seen memory, without the memory sentence and at its
own settings (30 steps, CFG 3, STG 1, nine windows: the first 37\,s of each clip, which keep 240 of the 365 return
pairs and 97 of the 99 close-pose ones, on 44 clips), and compare it per clip with the same renderer without memory (\cref{tab:untrained}). Consistency improves
only marginally, on 29 of 48 clips; fidelity worsens on 42, and Revisit and Gain fall. Our four-step renderer improves
on it in every column. Memory in the reference helps a renderer trained to read it, not one that merely receives it.

\begin{table}[!htbp]
\centering\footnotesize
\setlength{\tabcolsep}{3.5pt}
\caption{\textbf{Memory in a renderer not trained to read it}: paired difference from the stage-2 bidirectional
renderer without memory (seed 42, first 37\,s of each test clip), mean [95\% CI], and clips improved (of 48; for Revisit and Gain, of the 44 with close-pose
pairs). Lower LPIPS and higher Revisit and Gain are better.}
\label{tab:untrained}
\begin{tabular}{l cccc}
\toprule
 & Consistency$\downarrow$ & Fidelity$\downarrow$ & Revisit$\uparrow$ & Gain$\uparrow$ \\
\midrule
Stage 2 + memory & $-$.024 [$-$.047, $-$.001] & +.077 [+.058, +.094] & $-$.031 [$-$.077, +.014] & $-$.057 [$-$.111, $-$.005] \\
 & \textcolor{gray}{29} & \textcolor{gray}{6} & \textcolor{gray}{21} & \textcolor{gray}{15} \\
LTX-CWM (no memory) & $-$.076 [$-$.092, $-$.060] & $-$.114 [$-$.125, $-$.103] & +.125 [+.094, +.157] & +.112 [+.063, +.163] \\
 & \textcolor{gray}{43} & \textcolor{gray}{48} & \textcolor{gray}{40} & \textcolor{gray}{33} \\
\HL \model & \HL\textbf{$-$.152} [$-$.178, $-$.128] & \HL\textbf{$-$.152} [$-$.165, $-$.140] & \HL\textbf{+.204} [+.171, +.240] & \HL\textbf{+.202} [+.153, +.250] \\
\HL & \HL\textcolor{gray}{47} & \HL\textcolor{gray}{48} & \HL\textcolor{gray}{44} & \HL\textcolor{gray}{38} \\
\bottomrule
\end{tabular}
\end{table}

\begin{figure}[!htbp]
\centering
\includegraphics[width=\linewidth]{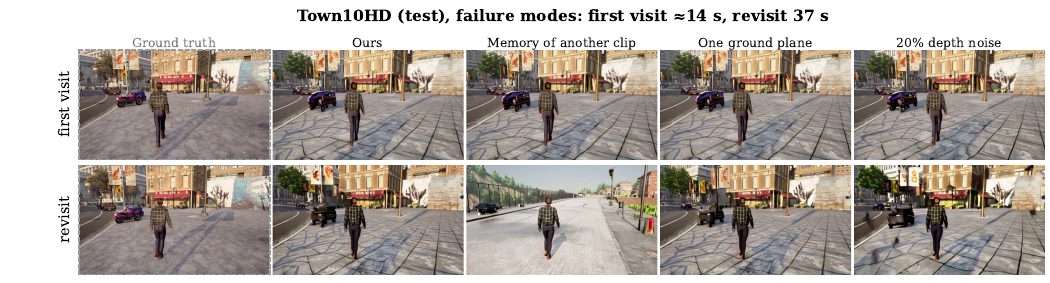}
\caption{\textbf{Failure modes} on a held-out clip. Memory from another clip makes the renderer draw that other place;
read through noisy depth, memory lands on the wrong surfaces and leaves smudges; read through a single ground plane it
still holds the paving and facades.}
\label{fig:failure}
\end{figure}

\paragraph{Degraded geometry and hidden memory (\cref{tab:geometry}, \cref{fig:failure}).} Only the geometry used to read memory changes;
the proxy in the renderer's reference stays the coarse one. Block depth averages the valid proxy depth over
$8{\times}8$ or $24{\times}24$ proxy pixels (the proxy is $336{\times}192$). Depth noise multiplies each frame's depth
by $\exp(0.2\,n)$, with $n$ standard normal on a $4{\times}6$ grid, bilinearly upsampled and drawn anew for every frame.
The ground plane replaces every non-sky depth with the distance along the pixel's ray to one horizontal plane, at the
median height of the points in the lower quarter of the frame, capped at 40\,m. Hidden memory bins each target pixel's
world point into 1\,m cubes (sky: 3\textdegree\ direction bins) and keeps a cube when a fixed hash of it falls below the
kept fraction, so a surface is shown or hidden alike in every frame; the gate still decides on the full memory, so every
variant uses memory on the same segments.

\paragraph{Geometry error.} On the pixels memory fills at the revisits (8.5 million pixels), the
relative error of each depth used to read memory, against CARLA's own depth, is: coarse proxy 2.8\% median (90th
percentile 25\%), $8{\times}8$ blocks 4.6\% (31\%), $24{\times}24$ blocks 10\% (47\%), 20\% noise 10\% (31\%), and one
ground plane 4.7\% (135\%). The ground plane is nearly exact on the paving, where most memory lands, and badly wrong on
walls; its 78\% of the gain reflects that split rather than tolerance to arbitrary error.

\begin{table}[!htbp]
\centering\small
\caption{\textbf{How precise must geometry be?} Memory read through exact, coarse and degraded depth (no
memory: .537). Cov.: pixels given memory. One backbone, seed 42.}
\label{tab:geometry}
\begin{tabularx}{0.75\linewidth}{@{}l *{3}{>{\centering\arraybackslash}X}@{}}
\toprule
Memory read through & Cons.$\downarrow$ & Fid.$\downarrow$ & Cov. \\
\midrule
exact depth (fine proxy) & \textbf{.468} & \textbf{.418} & 21\% \\
\HL coarse proxy (ours) & \HL .472 & \HL .422 & \HL 21\% \\
coarse, $8{\times}8$ blocks & .483 & .432 & 22\% \\
coarse, $24{\times}24$ blocks & .491 & .441 & 25\% \\
coarse, 20\% depth noise & .502 & .452 & 27\% \\
one ground plane & .486 & .435 & 20\% \\
\bottomrule
\end{tabularx}
\end{table}

\paragraph{Hiding part of the memory.} Showing only part of the memory surfaces, in 1\,m cells fixed over time, loses
the gain quickly (\cref{tab:hide}): three quarters keep about half of it, a quarter none. The loss is not confined to the
hidden surfaces. With a quarter kept, even the shown surfaces improve by only .011 over no memory, against .077 when all
memory is shown; with three quarters kept, the hidden surfaces still improve by .038. Hiding memory in 6\,m patches instead of 1\,m ones
recovers little (.534 and .516 for a quarter and a half, against .541 and .526), so at the one larger patch size we tried, fragmentation is not the main cause:
the renderer gains from memory in proportion to how much of it is shown, and draws little benefit from a small part of
it, even where that part is shown. Spatial LPIPS mixes neighbouring regions, so the shown/hidden split is indicative only.

\begin{table}[!htbp]
\centering\small
\caption{\textbf{Hiding part of the memory} (seed 42): the share of memory surfaces shown, in 1\,m cells, and
consistency on the surfaces shown and hidden, measured on the same split for every row.}
\label{tab:hide}
\begin{tabular}{l ccc}
\toprule
Memory shown & Consistency (all)$\downarrow$ & Shown surfaces$\downarrow$ & Hidden surfaces$\downarrow$ \\
\midrule
none (LTX-CWM) & .537 & .497 / .501 / .502 & .505 / .504 / .505 \\
25\% & .541 & .486 & .508 \\
25\%, 6\,m patches & .534 & -- & -- \\
50\% & .526 & .473 & .490 \\
50\%, 6\,m patches & .516 & -- & -- \\
75\% & .501 & .449 & .467 \\
\HL all (ours) & \HL\textbf{.472} & \HL\textbf{.420} / \textbf{.425} / \textbf{.426} & \HL\textbf{.427} / \textbf{.426} / \textbf{.423} \\
\bottomrule
\end{tabular}
\end{table}
\noindent Rows ``none'' and ``all'' list the three splits (25 / 50 / 75\%). A single caption for the whole take leaves
both our renderer and LTX-CWM unchanged (.472 and .537), so the gain does not come from the per-segment text.

\paragraph{Stale memory.} Memory taken from keyframes earlier than 12\,s is corrupted (red and blue swapped) before it
reaches the reference, a stand-in for memory that no longer matches the world (it does not change the world state), and each take is compared with the same take, same seed,
without recolouring. With the gate, the frames before 12\,s are unchanged (mean difference 0.3 of 255) and the 4\,s after
it shift by $\Delta E$ 4.4; memory on every segment already changes the frames before 12\,s (1.9 of 255), since it shows
2\,s-old memory everywhere, and shifts the next 4\,s by 7.7. Later, both read the recoloured memory on true returns
($\Delta E$ 12--16 at 28--40\,s), which is what memory is for: the change itself has to reach the renderer through the
world state or the caption (\cref{sec:conclusion}).

\paragraph{Gate placement.} We recompute, from geometry, the memory each variant of \cref{tab:ablation}
reads at the return frames (361 pairs; recomputed scores match the table within .002) and compare it with the scored
region. At the same number of memory pixels, the gate covers 67\% of the scored surfaces [63, 71] and random placement
49\%, but each covered pixel gains .078 [.061, .098] over no memory against .021 [.010, .032], from sources that are no
closer (distance ratio .90 against .77) and hardly older (21 against 17\,s). Recent surfaces cover 21\% and gain .009;
memory everywhere covers 97\% and gains .056 per pixel. Memory is worth most where the history has lapsed, beyond how
much of the scored region it reaches. The covered pixels differ between variants, so the per-pixel gains compare
different surfaces and are indicative only.

\FloatBarrier
\section{Generalization and control}\label{sec:appendix-ood}
\paragraph{Unreal Engine.} The renderer was trained on CARLA only. We run it, unchanged, on 21 held-out third-person
revisit walks rendered in Unreal Engine (nine environments, 14 of the walks in a train station), with proxies built the same way
and Unreal's extra classes merged into CARLA's vocabulary, so that buildings, props, terrain and floors become class 0
and the renderer reads almost only depth. The scenes give 166 return pairs with absences of 4.5--13\,s.
\Cref{tab:ue} compares it with the same renderer without memory: memory improves consistency on all 20 walks with
returns, by .071 (95\% interval over walks [.058, .083]), as on CARLA (.064); per environment it is positive in all 8
environments with returns (from .026 to .126; train station .069 over 13 walks), and resampling environments rather
than walks gives .073 [.054, .093]; raises Revisit from .47 to .64, and leaves
first visits unchanged.

\begin{table}[!htbp]
\centering\small
\caption{\textbf{Unreal Engine, never seen in training} (21 walks, 166 return pairs, 20 close-pose; seed 42). LPIPS on
static surfaces; first visits: frames before any return.}
\label{tab:ue}
\begin{tabular}{l ccccc}
\toprule
Model & Fidelity$\downarrow$ & Consistency$\downarrow$ & Revisit$\uparrow$ & Gain$\uparrow$ & First visits$\downarrow$ \\
\midrule
LTX-CWM (no memory) & .627 & .633 & .47 & .14 & .543 \\
\HL\model & \HL\textbf{.597} & \HL\textbf{.563} & \HL\textbf{.64} & \HL\textbf{.36} & \HL\textbf{.533} \\
Ground truth & -- & .328 & .80 & .67 & -- \\
\bottomrule
\end{tabular}
\end{table}

\begin{figure}[!htbp]
\centering
\includegraphics[width=\linewidth]{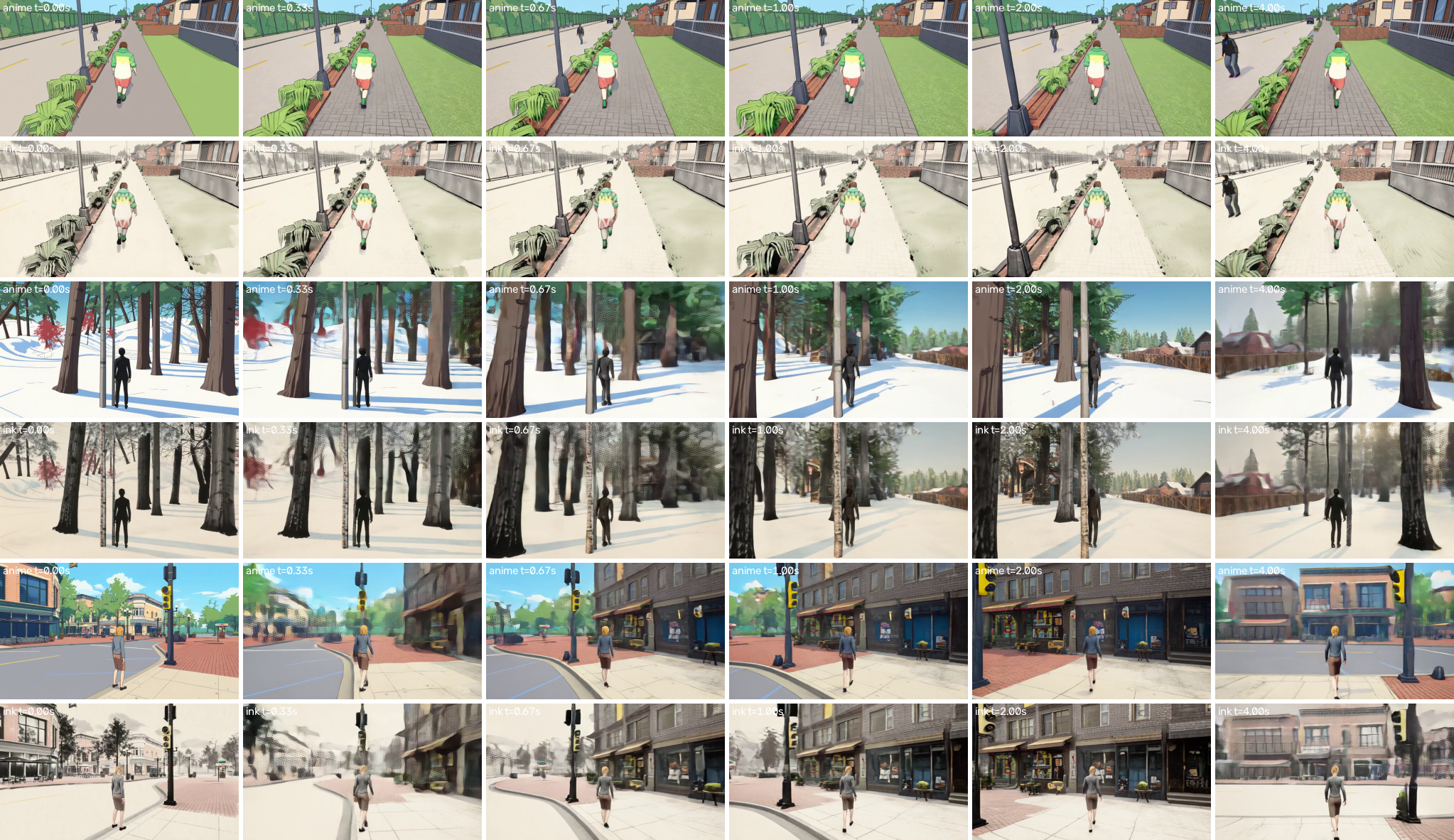}
\caption{\textbf{A restyled first frame} (anime, ink-wash) on a CARLA clip (top two rows) and two Unreal clips, frames
at 0--4\,s. The CARLA view keeps the style while it shows the first frame's surfaces; the Unreal views return to the
training look within 2\,s.}
\label{fig:style}
\end{figure}

\paragraph{Other styles.} Restyling only the first frame (anime and ink-wash, with an image-editing
model~\citep{wu2025qwenimage}) does not carry a style through a take (\cref{fig:style}). The style holds while the view
shows the first frame's surfaces, as on the CARLA clip, and gives way to the training look within 0.5--2\,s once new
surfaces appear, as on the Unreal clips; a style sentence in the caption has no visible effect, since no training
caption names one. Memory then keeps whatever the renderer drew. Carrying a style would need styled training data or a
style reference the renderer reads at every segment.

\begin{figure}[!htbp]
\centering
\includegraphics[width=\linewidth]{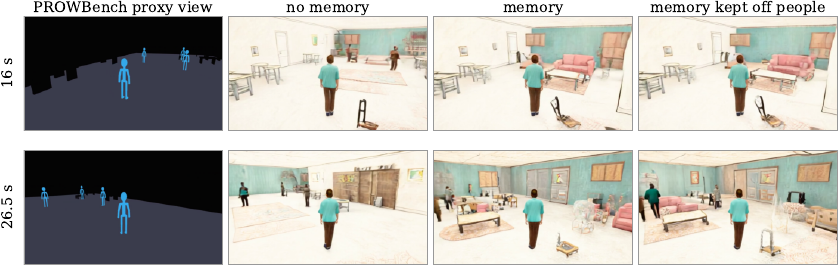}
\caption{\textbf{Memory painting over people the world state leaves unlabelled} (PROWBench, home, follow view). People
walk back into view at 16 and 26.5\,s (blue figures in the benchmark's proxy view). Under our class vocabulary they are
part of the static world, so memory brings back the floor and furniture drawn earlier over most of them; the renderer
without memory draws them. Keeping memory off people and animals restores some (26.5\,s).}
\label{fig:prow-failure}
\end{figure}

\paragraph{PROWBench.} We also run the renderer zero-shot on PROWBench~\citep{huang2026prowbench}, with proxies
ray-cast from its engine records in our camera and class vocabulary, and one caption per clip written from the first
frame. Its main track (5\,s clips) has no returns, so memory never opens and both renderers give identical videos:
box IoU .587 on the 14 views with a released first frame and .467 on 28 views whose first frame we synthesize from depth
(published for \scwm: .455 and .356). On its long track (10 clips of 30\,s), box IoU is unchanged (.345 against .352
without memory), but reappearance IoU falls from .461 to .398, almost entirely on one clip. Under CARLA's vocabulary,
people other than the protagonist are class 0, the static world, so memory paints the remembered background over
people who walk back into view; keeping memory off people and animals recovers part of the loss (.413). Memory is only
as safe as the world state's labels of what can move. Our numbers are not directly comparable with the published ones:
the camera is narrower, most first frames are synthesized, and the benchmark's VLM-scored metrics were not run. Per clip (\cref{tab:prow-clips}), the
reappearance loss comes almost entirely from one indoor clip whose people walk out and back twice
(\cref{fig:prow-failure}); the other clips with returns change by less than .01. Box IoU drops on one other clip, the urban park (.376 to .311),
and comes back when memory is kept off people (.386).

\begin{table}[!htbp]
\centering\small
\caption{\textbf{PROWBench long track, per clip} (10 clips of 30\,s, our camera and vocabulary). Box IoU of all
tracked entities over the clip; reappearance IoU of entities that leave and return (events: number of returns; --:
none). Masked: memory kept off people and animals.}
\label{tab:prow-clips}
\setlength{\tabcolsep}{4pt}
\begin{tabular}{@{}l ccc ccc c@{}}
\toprule
& \multicolumn{3}{c}{Box IoU$\uparrow$} & \multicolumn{3}{c}{Reappearance IoU$\uparrow$} & \\
\cmidrule(lr){2-4}\cmidrule(lr){5-7}
Clip (view) & no mem. & memory & masked & no mem. & memory & masked & events \\
\midrule
forest, long return (follow) & .583 & .585 & .583 & .064 & .055 & .055 & 1 \\
mountain, long return (first person) & .382 & .382 & .382 & -- & -- & -- & 0 \\
desert, long bends (first person) & .539 & .539 & .539 & -- & -- & -- & 0 \\
snow, pause and look (first person) & .338 & .338 & .328 & .768 & .768 & .772 & 3 \\
tunnel, pause and look (first person) & .322 & .322 & .322 & .545 & .545 & .545 & 2 \\
urban park, revisit (first person) & .376 & .311 & .386 & .558 & .554 & .549 & 9 \\
home, indoor (follow) & .216 & .207 & .234 & .371 & .068 & .146 & 8 \\
warehouse, combat (first person) & .176 & .175 & .167 & -- & -- & -- & 0 \\
desert, launch (follow) & .300 & .300 & .293 & -- & -- & -- & 0 \\
coast (follow) & .290 & .290 & .290 & -- & -- & -- & 0 \\
\midrule
Mean & .352 & .345 & .352 & .461 & .398 & .413 & \\
\bottomrule
\end{tabular}
\end{table}

\paragraph{Structure.} Memory replaces proxy pixels in the reference, so it could trade structure for appearance. On
all 2,931 frames that receive memory (48 clips), we segment the output (Mask2Former, ADE20K classes grouped into 10
street classes) and estimate its depth (Depth Anything V2, aligned per frame to the proxy depth). With memory,
agreement with the segmentation of the ground-truth frame rises from .780 to .810 (+.030 [.020, .040]; +.039 on memory
pixels), depth within 1.25$\times$ from .819 to .835 (+.016 [.008, .023]), and the masks of people and vehicles
are unchanged (person IoU with the proxy $-$.002 [$-$.009, .006], vehicle +.017 [$-$.006, .039]). Every person is
labelled on \dataset; on PROWBench, where most are not, memory can paint over them (\cref{sec:appendix-ood}).

\section{Development results and negative results}\label{sec:appendix-dev}
These clips (CARLA 9000–9003, 37\,s takes, two seeds) were used to choose checkpoints and settings. They are not a test
set, and no test result is drawn from them.

\begin{table}[!htbp]
\centering\small
\caption{Checkpoint selection on validation takes (4 clips $\times$ 2 seeds, 37\,s): LPIPS to ground truth over the take
and its last three windows; temporal LPIPS between frames 4\,s apart (a diagnostic of change over time, not of quality,
since frames are not aligned); colour error $\Delta E$ to ground truth; sharpness of the last window relative to ground
truth. ``e'': the exponential moving average of the student.}
\label{tab:dev}
\setlength{\tabcolsep}{3.2pt}\footnotesize
\begin{tabular}{@{}l c c c c c@{}}
\toprule
Model & steps & LPIPS take / last 3 $\downarrow$ & temporal LPIPS 4\,s & $\Delta E\downarrow$ & sharpness \\
\midrule
Bidirectional renderer with memory & 30 & .423 / .442 & .397 & 4.8 & 1.60 \\
Causal teacher (step 2{,}000) & 30 & .377 / .403 & .412 & 4.6 & 1.02 \\
\midrule
DMD 100 / 100e & 4 & .411 / .442 \ \ .414 / .450 & .427 / .447 & 7.9 / 7.0 & 1.71 / 2.39 \\
DMD 200 / 200e & 4 & .393 / .417 \ \ .396 / .426 & .403 / .431 & 6.5 / 5.9 & 1.05 / 1.93 \\
DMD 300 / 300e & 4 & \textbf{.374} / \textbf{.381} \ \ .384 / .408 & .379 / .420 & 4.3 / 5.1 & 0.85 / 1.69 \\
DMD 400 / 400e & 4 & .399 / .426 \ \ .379 / .401 & .364 / .413 & 10.4 / 4.3 & 0.57 / 1.50 \\
DMD 500 / 500e & 4 & .393 / .417 \ \ .378 / .401 & .412 / .412 & 5.2 / 4.1 & 1.63 / 1.48 \\
DMD 600 / \HL 600e (selected) & 4 & .375 / .389 \ \ \HL .377 / .398 & .409 / \HL .412 & 4.7 / \HL\textbf{3.8} & 1.27 / \HL 1.50 \\
\bottomrule
\end{tabular}
\end{table}

\paragraph{Checkpoint selection.} The live student is best on LPIPS at iteration 300, then washes out (colour error 10.4
and sharpness 0.57 at 400) and recovers only partly; its average improves steadily and stays within $\Delta E$ 3.8–4.3
from iteration 400 on (LPIPS within .003, colour error 4.3, 4.1, 3.8 at iterations 400, 500, 600). We stopped training
at iteration 600 and selected its average, the best in colour with LPIPS on the plateau, before any test clip was
rendered.

\paragraph{Always-on memory.} With memory shown on every window, the bidirectional renderer lost
0.2–0.7\,dB on first visits, which motivated the revisit gate. The causal renderer no longer needs that protection: without the gate, its
first-visit fidelity on \dataset is unchanged (.339 vs.\ .342, \cref{tab:ablation}).

\paragraph{Negative results.}
Before the recipe above, about 4{,}300 GPU-hours went into causal variants that did not reach the bidirectional
renderer. Three causes stand out.
\begin{itemize}[leftmargin=*,itemsep=1pt]
  \item \textbf{A recipe copied from another backbone.} Streaming CWM's recipe was designed for MiniMax-H3. On LTX-2.3,
        keeping the history at a non-zero noise level everywhere conflicted with LTX's use of timestep zero to mark
        conditioning tokens, which produced flashes. Chunk lengths copied in seconds rather than in latents were also
        wrong for this backbone.
  \item \textbf{Mismatched training and inference.} Clean history in training against noisy history at inference, and
        3-latent training segments against 8-latent inference segments, each cost a full training run before it was
        found.
  \item \textbf{Distilling a weak teacher.} The student inherits the teacher's long-horizon behaviour, so distillation is
        only worth running once the many-step causal model holds a full take.
\end{itemize}

\end{document}